\documentclass[11pt,a4paper]{article}

\usepackage[margin=1in]{geometry}
\usepackage{graphicx}
\usepackage{booktabs}
\usepackage{longtable}
\usepackage{array}
\usepackage{amsmath}
\usepackage{amssymb}
\usepackage[square,numbers]{natbib}  
\usepackage{hyperref}
\usepackage{multirow}
\usepackage{titling}      
\usepackage{xcolor} 

\usepackage{longtable}
\usepackage{siunitx}
\usepackage{array}
\usepackage{booktabs}
\usepackage{float}
\usepackage{placeins}
\usepackage[most]{tcolorbox}
\usepackage{caption}
\usepackage{makecell}

\usepackage{titlesec}
\titlespacing*{\section}{0pt}{1.5em}{0.8em}
\titlespacing*{\subsection}{0pt}{1.2em}{0.6em}

\usepackage{caption}
\usepackage{fancyhdr}
\makeatletter
\def\@maketitle{%
	\newpage
	\begin{center}%
		\let\footnote\thanks
		{\LARGE\bfseries \@title \par}%
		\vspace{1.7em}
		{\large \@author \par}%
		\vspace{1.5em}
	\end{center}%
	\par
}
\makeatother

\definecolor{linkblue}{RGB}{0,71,171}

\hypersetup{
	colorlinks=true,
	linkcolor=linkblue,
	citecolor=linkblue,
	urlcolor=linkblue,
	filecolor=linkblue,
}

\renewcommand{\abstractname}{\vspace{-0.5em}Abstract}

\title{\Large\bfseries Do News-Derived Sentiment Signals Improve Bitcoin Price Forecasting? Evidence from Large Language Models}

\author{
	\begin{minipage}[t]{0.45\textwidth}
		\centering
		\textbf{Maryam Fakhari}\\
		{\small Department of Electrical and Computer Engineering}\\
		{\small Isfahan University of Technology}\\
		{\small Isfahan 84156-83111, Iran}\\
		\texttt{\color{linkblue}m.fakhari@ec.iut.ac.ir}
	\end{minipage}
	\hfill
	\begin{minipage}[t]{0.45\textwidth}
		\centering
		\textbf{Mehran Safayani\thanks{Corresponding author.}}\\
		{\small Department of Electrical and Computer Engineering}\\
		{\small Isfahan University of Technology}\\
		{\small Isfahan 84156-83111, Iran}\\
		\texttt{\color{linkblue}safayani@iut.ac.ir}
	\end{minipage}
}

\date{}

\begin{document}
	
	\let\WriteBookmarks\relax
\def\floatpagepagefraction{1}
\def\textpagefraction{.001}

\newtcolorbox{promptbox}{
	width=0.95\linewidth,
	colback=gray!6,
	colframe=black,
	boxrule=0.6pt,
	arc=2mm,
	fontupper=\ttfamily\small,
	left=8pt,
	right=8pt,
	top=8pt,
	bottom=8pt
}

\maketitle

    \begin{abstract}
  		Cryptocurrency forecasting studies increasingly incorporate 
  		sentiment information under the assumption that textual signals 
  		improve predictive performance. Reliable sentiment signals would 
  		directly benefit AI-driven financial decision-support systems, yet 
  		the independent predictive value of news-derived sentiment remains 
  		insufficiently understood. This study investigates the predictive 
  		utility and limitations of news-derived sentiment for Bitcoin price 
  		forecasting using large language models (LLMs).
  		We construct a large-scale cryptocurrency news corpus and generate 
  		structured sentiment representations using two independent LLMs, 
  		DeepSeek-R1 and a quantized LLaMA 3 8B Instruct model. The 
  		framework captures directional impact, expected timeframe, and 
  		impact intensity, enabling qualitative analysis, quantitative 
  		classification, source-level reliability assessment, and downstream 
  		forecasting experiments. Processed datasets and implementation code 
  		are publicly released to support reproducibility.
  		Experimental results indicate consistently weak predictive utility 
  		of news-derived sentiment for short-term Bitcoin price direction. 
  		Across prediction horizons from 1 to 24 hours, classification 
  		performance remains close to chance, with weighted F1-scores near 
  		50--51\% and Cohen's $\kappa$ values fluctuating around zero. 
  		Substantial heterogeneity emerges across news providers, suggesting 
  		that source identity exerts a stronger influence on predictive 
  		signal reliability than model architecture or temporal filtering 
  		strategies. Although news-informed adjustments yield modest 
  		numerical improvements in Chronos, a pretrained time-series 
  		forecasting model, Diebold--Mariano tests indicate no statistically 
  		significant forecasting gains.	
  		These findings challenge optimistic assumptions regarding the 
  		predictive power of news-derived sentiment in cryptocurrency markets 
  		and highlight the importance of rigorous statistical validation, 
  		reproducibility, and source-aware evaluation in AI-driven financial 
  		decision-support systems.
  	\end{abstract}
  	
%

%

	\section{Introduction}
	
	The rapid expansion of the cryptocurrency ecosystem has attracted increasing attention from both retail and institutional investors, resulting in substantial capital inflows into this emerging market. In parallel, the number of active cryptocurrency wallets has grown steadily alongside a notable rise in academic research focused on cryptocurrency price prediction. This concurrent growth underscores the increasing economic relevance of digital assets and reflects the intensified scientific effort aimed at modeling and understanding their complex and highly volatile market dynamics~\cite{john2024cryptocurrency, zhong2023lstm}.
	
	Cryptocurrency markets exhibit substantially higher volatility compared to traditional financial markets such as equities or foreign exchange. Prior studies attribute this instability to rapid technological developments, speculative investor behavior, and uncertainty in global regulatory environments, leading to sharp price fluctuations across multiple time scales~\cite{jeong2019improving, john2024cryptocurrency}. These characteristics make cryptocurrencies particularly suitable for short-term trading strategies and algorithmic forecasting, while simultaneously posing significant modeling challenges due to their non-stationary and interdependent market dynamics.
	
	Existing forecasting research primarily utilizes four categories of input features: (i) historical price and volume, (ii) technical indicators, (iii) blockchain-derived on-chain metrics, and (iv) sentiment signals extracted from online platforms. Among these, price data remains the most widely adopted due to its availability and central role in time-series modeling. Technical indicators are also commonly used, providing structured representations of short-term fluctuations and momentum patterns. More recently, sentiment information has gained increasing relevance as an explanatory factor in market behavior~\cite{yousaf2024comprehensive}.
	
	Sentiment data captures collective market behavior in cryptocurrency ecosystems and can be extracted from social media platforms such as Twitter and Reddit, as well as structured textual sources including press releases, news articles, industry reports, and analyst blogs across multiple languages. While social media remains the dominant source in prior studies, news-based sentiment has been less extensively investigated despite evidence of its relevance in financial markets~\cite{john2024cryptocurrency, hajek2022fuzzy, basole2024complex}.
	
	Despite the growing use of sentiment information in cryptocurrency forecasting, several important limitations remain unresolved in the literature. First, most existing studies rely heavily on easily accessible behavioral signals such as Twitter, Reddit, or Google Trends, while cryptocurrency news remains comparatively underexplored despite its potential relevance to financial decision making. Second, relatively few studies rigorously evaluate whether sentiment signals provide meaningful predictive information beyond historical price dynamics, and many report performance improvements without systematically assessing agreement beyond chance or statistical significance. Third, processed sentiment datasets and reproducible implementations are rarely released, limiting transparency, benchmarking, and independent validation.
	
	More fundamentally, the predictive utility of news-derived sentiment for cryptocurrency forecasting remains unclear under rigorous empirical evaluation. This motivates a systematic investigation of whether news-derived signals genuinely contribute to short-term Bitcoin forecasting and under what conditions such signals provide informative value.
	
	The main contributions of this study are summarized as follows:
	
	\begin{itemize}
		
		\item We provide a structured analysis of the cryptocurrency forecasting literature to identify key methodological limitations, including the predominant reliance on social media signals, limited reproducibility, and the insufficient investigation of news-derived sentiment as an independent predictive signal beyond historical market information.
		
		\item We provide a rigorous empirical characterization of the predictive limits of news-derived sentiment in cryptocurrency forecasting. Through systematic qualitative and quantitative analysis across 24 prediction horizons, two LLM architectures, and multiple filtering strategies, we investigate whether news sentiment provides meaningful predictive information beyond historical price dynamics.
		
		\item We introduce a dual-LLM sentiment extraction framework combining DeepSeek-R1 and a quantized LLaMA 3 8B Instruct model, incorporating inter-model consistency validation as a quality control mechanism. The framework employs cross-model agreement filtering to isolate high-confidence sentiment samples and assess the reliability of sentiment extraction for downstream forecasting tasks.
		
		\item We conduct a comprehensive analysis of source-level variability in sentiment reliability, systematically evaluating more than 50 individual news providers. The analysis reveals source identity as a dominant determinant of predictive signal reliability, providing actionable guidance for the construction of news-aware cryptocurrency forecasting systems.
		
		\item We evaluate a threshold-based news-aware integration mechanism that incorporates sentiment signals into the Chronos time-series forecasting model without architectural modification. Statistical significance is formally assessed using the Diebold--Mariano test to determine whether observed forecasting improvements extend beyond chance-level variation.
		
		\item We construct and publicly release two synchronized benchmark datasets: (i) a cryptocurrency news corpus spanning 2020--2025 aligned with high-frequency Bitcoin market data from Binance, and (ii) an LLM-derived sentiment annotation dataset generated using the proposed dual-LLM framework, thereby addressing an important reproducibility limitation in prior research.
		
	\end{itemize}

	\section{Literature Review and Requirements}
	
	A structured literature review was conducted to identify relevant studies on cryptocurrency forecasting, forming the basis of Table~\ref{tab:literature-review}. Initial candidate works were drawn from two recent comprehensive surveys~\cite{yousaf2024comprehensive,john2024cryptocurrency}. To ensure broader coverage, this selection was complemented by a targeted search on Google Scholar, emphasizing studies that incorporate sentiment information in cryptocurrency price forecasting. From this corpus, only studies explicitly integrating sentiment features were retained, enabling an examination of how sentiment is utilized within predictive models and facilitating a systematic methodological comparison.
	
	Table~\ref{tab:literature-review} summarizes the key characteristics of the reviewed studies, organized under the following columns: \texttt{Reference}, \texttt{Year}, \texttt{Input Data Categories} (e.g., price data, technical indicators, and sentiment-related features), \texttt{Prediction Target}, \texttt{Sentiment Data Type} (e.g., Twitter, news articles, Google Trends), \texttt{Sentiment Data Availability}, \texttt{Baseline Evaluation (Without Sentiment)}, and \texttt{Code Availability}. Sentiment datasets are marked as available if they are publicly released, referenced in benchmark studies, or stated to be accessible upon request. The \texttt{Baseline Evaluation (Without Sentiment)} column indicates whether each study assesses predictive performance both with and without sentiment features, allowing evaluation of the incremental contribution of sentiment information. Finally, \texttt{Code Availability} documents whether implementation code can be accessed through public repositories such as GitHub. Collectively, these attributes provide a transparent and consistent basis for comparing the role of sentiment information across the cryptocurrency forecasting literature.
	
	The review reveals a pronounced increase in sentiment-based cryptocurrency forecasting studies after 2020, indicating growing interest in incorporating behavioral signals into time-series prediction models. Most approaches integrate sentiment indicators with price-based features, while a subset further incorporates technical indicators and blockchain-derived data to enhance predictive performance~\cite{jaquart2021short,ben2025forecasting}. Bitcoin dominates the literature, likely due to its market prominence, high liquidity, and long-term data availability, whereas Ethereum emerges as the second most frequently analyzed cryptocurrency, reflecting its sustained role within the digital asset ecosystem.
	
	Regarding sentiment sources, Twitter and Google Trends are the most widely employed, primarily due to their public accessibility and real-time availability. Twitter-based sentiment is often used as the primary behavioral signal, with additional metadata features such as engagement metrics (favorite\_count, retweet\_count) and user attributes (follower\_count, user\_verified) capturing variations in market attention and information diffusion~\cite{jain2023analyzing}. Google Trends represents the second most common source, reflecting aggregated public interest in cryptocurrency-related search queries. In contrast, news-derived sentiment and corporate disclosures remain comparatively underexplored, despite offering more structured, curated, and potentially market-relevant information.
	
	A key limitation across existing studies is the limited availability of processed sentiment datasets and implementation code. Preprocessing steps, including filtering, aggregation, and normalization, substantially influence sentiment signals; thus, the absence of processed data restricts reproducibility and impedes rigorous cross-study comparisons. Furthermore, only a small subset of studies explicitly evaluates models both with and without sentiment inputs, limiting the ability to quantify the incremental contribution of sentiment information to forecasting performance.
	
	Overall, the review highlights several clear gaps in the literature. Despite the growing adoption of sentiment information in cryptocurrency forecasting, reproducibility remains constrained due to the infrequent release of processed datasets and code. Additionally, the reliance on readily accessible sources such as Twitter and Google Trends limits the diversity of sentiment signals examined. These limitations underscore the need for more transparent experimental protocols, systematic benchmarking, and broader exploration of sentiment sources to accurately assess the contribution of sentiment features in cryptocurrency price prediction.

	\section{Methodology}
	This section outlines the methodological framework employed in this study. It details the datasets used, the procedures for analyzing the impact of news on cryptocurrency price dynamics, and the metrics applied to evaluate predictive performance.
	
	\subsection{Data Description}
	This section describes the datasets used in this study, including historical Bitcoin price data, cryptocurrency news articles, and the constructed News Analysis Dataset derived from feature extraction.
	
	\subsubsection{Historical Bitcoin Price Data}
	In this study, historical cryptocurrency market data were used as the primary foundation for analysis and experimentation. Data collection was conducted using the CryptoCurrency eXchange Trading (CCXT) library. Specifically, OHLCV time series data for the BTC/USDT trading pair were retrieved from the Binance exchange. 
	
	The raw data underwent post-processing to ensure quality and consistency, including timestamp standardization, handling missing or duplicate records, and verifying uniform temporal intervals. For analysis, the data were resampled to hourly closing prices, providing a balance between capturing meaningful market fluctuations and reducing high-frequency noise. This hourly resolution is a widely accepted practice in financial time series studies and aligns with typical cryptocurrency trading and risk management strategies.
	
	\subsubsection{Cryptocurrency News Data}
	
	\renewcommand{\arraystretch}{1.1}
	\begin{table*}
		\caption{Sample of raw cryptocurrency news data retrieved from CryptoCompare.}\label{tab:news_raw}
		\centering
		\begin{tabular}{@{} >{\raggedright\arraybackslash}p{3.5cm} >{\raggedright\arraybackslash}p{13.5cm} @{}}
			\toprule
			\textbf{Key} & \textbf{Value} \\
			\midrule
			id & 23774820 \\
			guid & 2CUMOMZ44FBGJLWGEVJOS5TWS4 \\
			published\_on & 2024-02-26 16:31:50 \\
			imageurl & https://resources.cryptocompare.com/news/5/23774820.jpeg \\
			title & Bitcoin Investment Products Saw Inflows of \$570M Last Week: CoinShares \\
			url & https://www.coindesk.com/... \\
			body & Crypto-focused investment products saw the fourth consecutive week of inflows, data shows ... \\
			tags & Markets | news | Trading | Investing \\
			upvotes & 0 \\
			downvotes & 0 \\
			categories & BTC | MARKET | TRADING \\
			source & coindesk \\
			\bottomrule
		\end{tabular}
	\end{table*}
	
	To investigate the influence of news on cryptocurrency price dynamics, a comprehensive corpus of news articles was collected from \textit{CoinDesk} \cite{coindeskdata2025} Data. The data collection process was configured to align with the objectives of this study, including topic filtering for major cryptocurrencies such as \textit{Bitcoin} and \textit{Ethereum}, restriction to English-language content, and temporal indexing to preserve chronological consistency.
	
	A recursive extraction process was employed to iteratively retrieve all available articles until no additional items were returned, resulting in a robust and temporally consistent dataset suitable for analyzing the effects of news on cryptocurrency prices. The collected dataset spans the period from \textit{January 1, 2020} to \textit{January 1, 2025} and has been publicly released via the Hugging Face Datasets platform
	\cite{coindesk_dataset_2026}.
	
	The dataset contains rich content and metadata for each article. Table~\ref{tab:news_raw} provides a representative sample, including unique identifiers such as \texttt{id} and \texttt{guid}, the publication timestamp noted by \texttt{published-on}, textual fields including \texttt{title} and \texttt{body}, and additional metadata such as \texttt{source}, \texttt{tags}, \texttt{categories}, and user engagement metrics including \texttt{upvotes} and \texttt{downvotes}. This structure ensures that the dataset can be reliably integrated into quantitative and qualitative analyses of news-price interactions.
	
	\subsubsection{Feature Extraction from News}
	
	\begin{figure*}
		\centering
		\includegraphics[height=18.5cm,width=15cm]{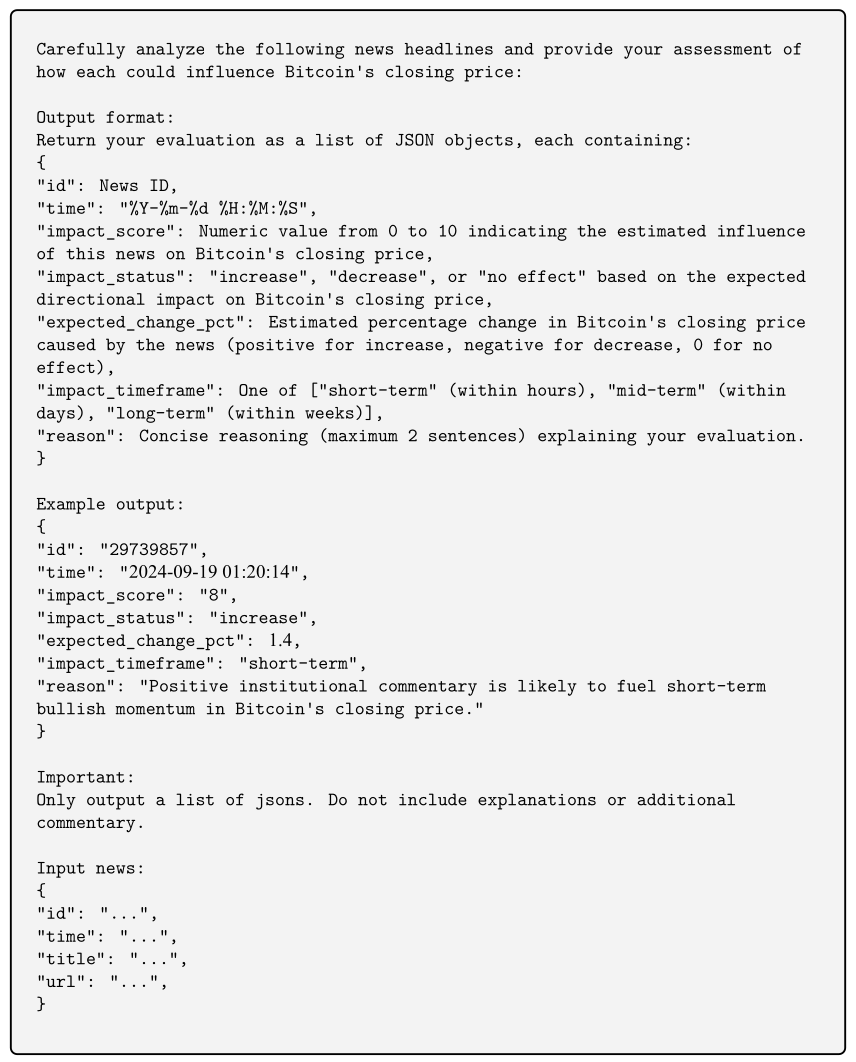}
		\caption{Example prompt for structured news-impact extraction.}
		\label{analysis-prompt}
		\centering
	\end{figure*}
	
	\renewcommand{\arraystretch}{1.1}
	\begin{table}
		\centering
		\caption{Example of news analysis output by \texttt{DeepSeek}.}
		\label{tab:news_llm_sample}
		\begin{tabular}{>{\raggedright\arraybackslash}m{3cm} >{\raggedright\arraybackslash}m{4.5cm}}
			\toprule
			\textbf{Key} & \textbf{Value} \\
			\midrule
			id & 23774820 \\
			title & Bitcoin Investment Products Saw Inflows of \$570M Last Week: CoinShares \\
			impact-score & 8 \\
			impact-status & increase \\
			impact-timeframe & short-term \\
			expected-change-pct & 2 \\
			reason & Large ETF inflows directly correlate with bullish price pressure. \\
			\bottomrule
		\end{tabular}
	\end{table}
	
	Transforming unstructured news into structured and analyzable representations is a critical step in sentiment-aware forecasting. In this study, large language models (LLMs) were employed for semantic feature extraction from news text. Specifically, we utilized a 4-bit quantized version of the LLaMA~3~8B Instruct model~\cite{meta2024llama3}, which enables efficient inference on resource-constrained hardware while preserving strong language understanding capabilities. The quantized implementation was adopted from the UnsLoTH framework~\cite{unsloth2024}, allowing memory-efficient deployment without significant performance degradation.
	
	In addition, we employed DeepSeek-R1~\cite{deepseek2024r1}, a reasoning-oriented large language model, to generate complementary sentiment representations via an API-based inference pipeline. The use of multiple LLMs enhances the robustness of sentiment extraction by capturing diverse semantic perspectives present in cryptocurrency-related news.
	
	Figure~\ref{analysis-prompt} illustrates the prompt provided to the language model for evaluating the potential impact of news on Bitcoin's closing price. The prompt enforces a strict \texttt{JSON}-only response format, ensuring that outputs are directly machine-readable and can be stored or analyzed without additional preprocessing. 
	
	Prior studies have extensively employed news headlines, rather than full article bodies, for financial market prediction tasks. Moreover, the reviewed literature does not report a consistent performance gain from incorporating full news articles in addition to headlines~\cite{ashtiani2023news}. In line with these observations, our experiments show no significant difference in the analysis generated by the model when using only news headlines compared to providing additional information such as article bodies or external URLs. Consequently, we adopt a headline-only input strategy, which substantially reduces token usage while enabling faster inference, lower computational cost, and more efficient large-scale analysis.
	
	In the defined output structure for news analysis, each news item uses its existing unique identifier to enable precise tracking and referencing. The \texttt{impact-score} attribute quantifies the intensity of the news's effect on a scale from 0 to 10, providing a numerical assessment of its potential influence on Bitcoin's closing price. The \texttt{impact-status} field specifies the expected directional impact, indicating whether Bitcoin's price is likely to \texttt{increase}, \texttt{decrease}, or remain unaffected \texttt{no effect}. The \texttt{impact-timeframe} attribute defines the expected duration of the impact and can be short-term meaning within hours, mid-term meaning within days, or long-term meaning within weeks, which is important for temporal analysis and forecasting market trends. The \texttt{expected-change-pct} field estimates the percentage change in Bitcoin's closing price resulting from the news, reflecting the magnitude of the impact. Finally, the \texttt{reason} field provides a concise, two-sentence explanation supporting the assessment.
	
	Table~\ref{tab:news_llm_sample} presents an example output from a large language model corresponding to the news sample in Table~\ref{tab:news_raw}. In this example, the news item has the id \texttt{23774820} and an \texttt{impact-score} of 8, indicating a substantial market effect. The \texttt{impact-status} is \texttt{increase}, suggesting that Bitcoin's price is expected to rise after the news. The \texttt{impact-timeframe} is short-term, meaning the effect is likely to be observable within hours of publication. The \texttt{expected-change-pct} is 2 percent, representing the predicted price change. Finally, the \texttt{reason} field provides a brief explanation of the assessment, emphasizing the direct correlation between large ETF inflows and bullish price pressure. This structured approach combines quantitative metrics with qualitative reasoning, enabling accurate and reliable analysis of news items and their potential impact on Bitcoin price movements.
	
	Subsequently, a post-processing step was applied to refine and enhance the quality of the results. News items labeled as having \texttt{no effect} were excluded from further analysis, as they provided limited analytical value in this study. Additionally, samples with syntactic or structural errors that prevented meaningful processing were removed. For instance, anomalous values such as \texttt{'Short-term and Long-term'} for \texttt{impact\_timeframe} or \texttt{'uncertain'} and \texttt{'neutral'} for \texttt{impact\_status} were filtered out. This procedure ensured that the final dataset included only valid and impactful analyses, avoiding the propagation of low-quality or misleading entries. 
	
	This structured dataset has been published by the authors~\cite{impact_dataset_2026}, enabling reproducibility and further research in sentiment-aware forecasting.

	\subsubsection{Dataset Validation}
	
	The cryptocurrency news employed in this study was sourced from CryptoCompare, a leading provider of digital asset market data since 2014. The platform covers more than 5,300 cryptocurrencies and 240,000 trading pairs, and provides access to historical prices, order books, social metrics, and market indices \cite{cryptocompare}.
	
	It is important to note that CryptoCompare operates as a news aggregation platform, standardizing content collected from independent publishers without altering editorial material. This aggregation process supports impartiality and enhances the overall reliability of the data for academic validation and research purposes. At the time of data collection and distribution, the CryptoCompare infrastructure was operated under CoinDesk Data\footnote{CoinDesk Data acquired CryptoCompare in October 2024 and currently manages its data services.}. While the factual accuracy of each article ultimately depends on its original publisher, the aggregation and normalization process ensures objectivity, reproducibility, and structural consistency, making the dataset well suited for scientific analysis.
	
	Validation of the model-generated analyses is also essential for assessing the reliability of the news-based predictions. This stage evaluates the correctness, robustness, and coherence of the outputs generated by large language models. The validation framework comprises two complementary components, described below.
	
	\paragraph{Human Expert Evaluation of Model Reasoning}
	examines the model’s reasoning and the extent to which its explanations align with the content of each news item. In addition to producing structured qualitative and quantitative indicators, the language model is required to generate a dedicated \texttt{reason} field that explains the rationale behind each prediction. This additional output is essential for validating whether the model’s assessments are logically justified.
	
	In this stage, a subset of news items and their corresponding analyses are randomly sampled for manual review. The researcher then examines whether the provided explanations are logically coherent and grounded in the information present in the news text and the broader market context. For example, during the evaluation we observed that the models correctly associated regulatory restrictions on a cryptocurrency with downward price movement and provided clear reasoning to justify this association. Overall, the human expert review confirmed that the model-generated explanations comply with the news content and market context, showing that the analyses are logically consistent and well justified.

	\paragraph{Inter-Model Consistency Analysis}
	
	involves comparing the outputs of multiple large language models. The collected news dataset is provided to two independent models, each of which generates a structured analysis. The resulting outputs are then compared to assess the degree of agreement between the models. To quantify alignment, we employ the following metric:
	
	\begin{equation}
		\text{Percent Matching} = \frac{N_{\text{matched}}}{N_{\text{total}}} \times 100,
	\end{equation}
	
	where $N_{\text{matched}}$ represents the number of analyses for which both models produced matching outputs under a given criterion, and $N_{\text{total}}$ denotes the total number of shared news items.
	
	Out of 99,194 news items collected in 2024, post-processing yielded 89,374 valid samples for the \texttt{LLaMA} model and 78,527 valid samples for the \texttt{DeepSeek} model. For comparison, we identified news items processed by both models, resulting in 73,115 shared samples. This overlap provides a standardized evaluation set under identical conditions.
	
	\renewcommand{\arraystretch}{1.2}
	\begin{table*}[t]
		\centering
		\caption{Number and percentage of matching analyses between DeepSeek and LLaMA under different matching criteria.}
		\label{tab:percent_matching}
		\renewcommand{\arraystretch}{1.1}
		\small
		\begin{tabular}{>{\raggedright\arraybackslash}m{10cm} >{\centering\arraybackslash}m{3cm}>{\centering\arraybackslash}m{3cm}}
			\toprule
			Matching Criterion & \# Matches & Percent Matching \\
			\midrule
			id + impact-status & 61368 & 83.93 \\
			id + impact-status + impact-timeframe & 33108 & 45.28 \\
			id + impact-status + impact-score & 12204 & 16.69 \\
			id + impact-status + impact-timeframe + impact-score & 6622 & 9.06 \\
			\bottomrule
		\end{tabular}
	\end{table*}
	
	As shown in Table~\ref{tab:percent_matching}, the highest agreement occurs under the \texttt{id + impact-status} criterion, with 61,368 matched analyses. This strong consistency indicates that model outputs are not random but reflect stable and meaningful patterns learned from the data. Although both models show strong alignment on directionality, consistency drops when comparing more granular attributes such as the impact timeframe and impact score, reflecting the greater difficulty of estimating temporal horizons and quantifying impact intensity. Under the most restrictive criterion the agreement rate falls substantially, indicating that the models employ different heuristics when generating fine-grained assessments.
	
	Overall, these findings suggest that while the models differ in their detailed judgments, their high consistency on core directional analysis demonstrates empirical reliability and supports their use as credible tools for news-driven market interpretation and downstream forecasting.

	\subsection{Analysis Methods}
	
	This section describes the methods used to examine the impact of news on cryptocurrency price fluctuations, organized into three components: qualitative visualization, quantitative classification, and integration of news impact into model predictions.
	
	\subsubsection{Qualitative Analysis via Visualization}
	In this part, we examine the qualitative influence of news on cryptocurrency volatility using visualization-based techniques. 
	The news dataset for the selected period is retrieved, retaining only items with a clearly defined positive or negative impact while discarding neutral items. Corresponding price data are collected to ensure precise temporal alignment with news events. A price chart is generated where each news item is plotted as a point—green markers for positive-impact news and red markers for negative-impact news—enabling simultaneous observation of price movements and news occurrences to identify potential correlation patterns.
	
	The analysis is then extended to an hourly resolution. Each news timestamp is rounded to the nearest hour, and when multiple items occur within the same hour, the dominant impact label is assigned. Price data are aggregated into hourly close values to form a unified time series. An hourly chart is subsequently produced with the same color-coded annotation scheme. This coarser granularity provides a broader temporal perspective and facilitates comparative interpretation across longer periods.
	
	\subsubsection{Quantitative Analysis via Classification}
	\label{subsubsec:quantitative_analysis_via_classification}
	
	For the classification-based analysis, a systematic multi-step data preparation process was employed. First, news analysis outputs were restricted to a specific period, with each item containing key features such as a unique identifier, publication timestamp, impact score, impact status, and impact timeframe. Next, Bitcoin price data for the same period were collected, including timestamps and corresponding closing prices. News items and price data were aligned using an \texttt{as-of merge}, matching each news item to the closest available market price at the time of publication.
	
	For classification labeling, the average closing price over the prediction horizon was computed for each news item, where the prediction horizon represents a single step or a defined future interval. The difference between this future average price and the price at the news timestamp was calculated, and news items were labeled as \textit{increase} if the future average price exceeded the current price, and \textit{decrease} otherwise.
	
	The resulting dataset is fully structured, comprising news items, their impact features, and labels derived from subsequent price movements. This labeled dataset is subsequently employed in the quantitative price-news analysis to investigate the predictive relationship between news-derived information and future Bitcoin price movements.
		
	\subsubsection{Integration of News Features into Forecasting}
	\label{subsubsec:news_features}
	
	The third component of our methodology focuses on explicitly incorporating news-driven signals into the numerical forecasts generated by time-series models. Unlike the qualitative and quantitative analyses described earlier, this approach introduces a customized adjustment mechanism that refines model predictions based on contemporaneous news information.
	
	The prediction task is performed on an hourly Bitcoin closing-price dataset, structured for supervised learning. Each instance comprises a fixed-length input sequence, the corresponding actual target value, and the predicted value generated by the forecasting model. For each prediction instance, all news items published within the time span of the input sequence are retrieved and aligned, ensuring that only relevant, context-specific news contributes to the adjustment.
	
	News impact is subsequently incorporated into the prediction process under two distinct scenarios. In the first scenario, referred to as \textit{Standard News Integration}, a lightweight adjustment strategy is applied based on aggregated news sentiment. Specifically, each news item is assigned a score of $+1$ or $-1$ according to its estimated directional impact on the market. The aggregated sentiment score associated with each prediction instance is then used to apply a uniform correction factor of $\pm0.001$ to the model output, formulated as follows:
		\[
	\hat{y}_{\text{final}} = \hat{y}_{\text{model}} \;\pm\; 
	0.001\,\hat{y}_{\text{model}}.
	\]
	
	In the second scenario, referred to as \textit{Proposed News Adjustment}, only news items with an impact score of 8 or higher are considered in order to emphasize highly influential events. To capture both short- and medium-term informational effects, the last ten short-term news items and the first ten medium-term news items associated with each prediction instance are selected. Each news item is assigned a directional score of $+1$ for positive-impact news and $-1$ for negative-impact news.
	
	The aggregated sentiment score is subsequently compared against predefined decision thresholds of $\pm8$. Scores within the interval $[-8, +8]$ are treated as neutral, and no adjustment is applied to the model prediction. When positive sentiment dominates (aggregated score $\geq +8$), a corrective factor of $+0.001$ is applied; conversely, when negative sentiment dominates (aggregated score $\leq -8$), a corrective factor of $-0.001$ is used. The correction term is multiplied by the model prediction and incorporated into the final forecast. As in the first scenario, the correction factor is multiplied by the model prediction to produce the final forecast.
	
	\subsection{Evaluation Metrics}
	
	To systematically assess the influence of news on cryptocurrency price prediction, both classification and regression metrics are employed, complemented by statistical tests to evaluate the significance of observed differences.
	
	For classification analysis, the task involves predicting directional movements (\textit{Increase} or \textit{Decrease}). Standard metrics derived from the confusion matrix, including Accuracy, Precision, Recall, and F1-score, are computed as follows:
	
	\begin{equation}
		\text{Accuracy} = \frac{TP + TN}{TP + TN + FP + FN},
	\end{equation}
	
	\begin{equation}
		\text{Precision} = \frac{TP}{TP + FP},
	\end{equation}
	
	\begin{equation}
		\text{Recall} = \frac{TP}{TP + FN},
	\end{equation}
	
	\begin{equation}
		\text{F1-score} =
		2 \cdot
		\frac{\text{Precision} \cdot \text{Recall}}
		{\text{Precision} + \text{Recall}}.
	\end{equation}
	
	Since class frequencies may vary across prediction horizons, weighted averages of Precision, Recall, and F1-score are reported, where each class contributes proportionally to its support.
	
	To evaluate whether classification performance exceeds chance-level agreement, Cohen’s kappa coefficient ($\kappa$) is computed alongside accuracy. Cohen’s $\kappa$ measures agreement between predicted and true labels while correcting for chance agreement~\cite{cohen1960coefficient}:
	
	\begin{equation}
		\kappa = \frac{p_o - p_e}{1 - p_e},
	\end{equation}
	
	where $p_o$ denotes observed agreement and $p_e$ denotes expected agreement under random chance. A $\kappa$ value of 0 indicates performance equivalent to random agreement, while negative values indicate worse-than-chance performance and higher values indicate stronger agreement beyond chance.
	
	For regression-based evaluation, Mean Squared Error (MSE), Mean Absolute Error (MAE), and Root Mean Squared Error (RMSE) are used to quantify forecasting accuracy:
	
	\begin{equation}
		\text{MSE} =
		\frac{1}{n}
		\sum_{i=1}^{n}
		(y_i - \hat{y}_i)^2,
	\end{equation}
	
	\begin{equation}
		\text{MAE} =
		\frac{1}{n}
		\sum_{i=1}^{n}
		|y_i - \hat{y}_i|,
	\end{equation}
	
	\begin{equation}
		\text{RMSE} =
		\sqrt{
			\frac{1}{n}
			\sum_{i=1}^{n}
			(y_i - \hat{y}_i)^2
		},
	\end{equation}
	
	where $y_i$ and $\hat{y}_i$ denote observed and predicted values, respectively.
	
	To assess whether performance differences between news-enhanced and baseline forecasting models are statistically significant, the Diebold--Mariano (DM) test~\cite{harvey1997testing} is applied. The test evaluates the null hypothesis of equal predictive accuracy between two competing forecasts. The loss differential is defined as:
	
	\begin{equation}
		d_i = L_{1,i} - L_{2,i},
	\end{equation}
	
	where $L_{1,i}$ and $L_{2,i}$ represent the loss values of the baseline and news-enhanced models, respectively. The DM statistic is then computed as:
	
	\begin{equation}
		\text{DM} =
		\frac{\bar{d}}
		{\sqrt{\hat{V}(\bar{d})}},
	\end{equation}
	
	where $\bar{d}$ is the mean loss differential and $\hat{V}(\bar{d})$ is its variance, adjusted for autocorrelation due to forecast overlap. Statistical significance is assessed using the corresponding p-value, with a significance level of 0.05 adopted throughout the study. A p-value below this threshold indicates a statistically significant difference in predictive accuracy between competing models.
	
	Together, these metrics provide a comprehensive evaluation framework combining directional accuracy assessment and statistically grounded comparison of forecasting performance, enabling robust evaluation of news-derived signals in cryptocurrency prediction tasks.

	\section{Experiments and Results}
	This section presents the evaluation of our forecasting framework, highlighting both qualitative and quantitative analyses of how news-driven sentiment influences cryptocurrency price predictions. All code and scripts used to reproduce these experiments, are publicly available on GitHub
	~\cite{github_code_2026}.
	
	\subsection{Qualitative Price-News Analysis}
	
	\begin{figure*}[htbp]
		\centering
		\includegraphics[height=9cm,width=17cm]{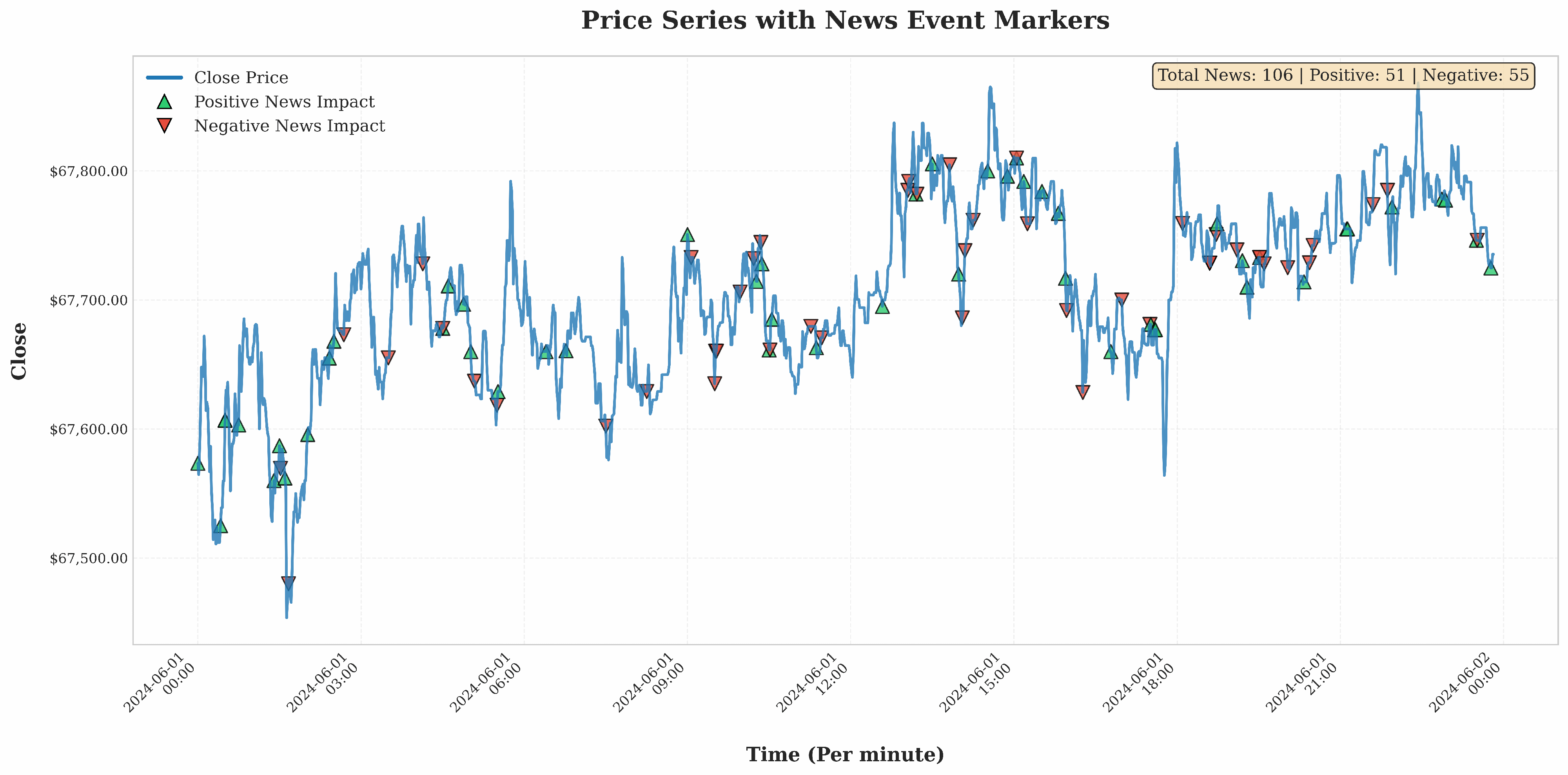}
		\caption{Minute-level Bitcoin price movements from 1-2 June 2024 with annotated news events.}
		\label{minutely}
	\end{figure*}
	
	\begin{figure*}[htbp]
		\centering
		\includegraphics[height=9cm,width=17cm]{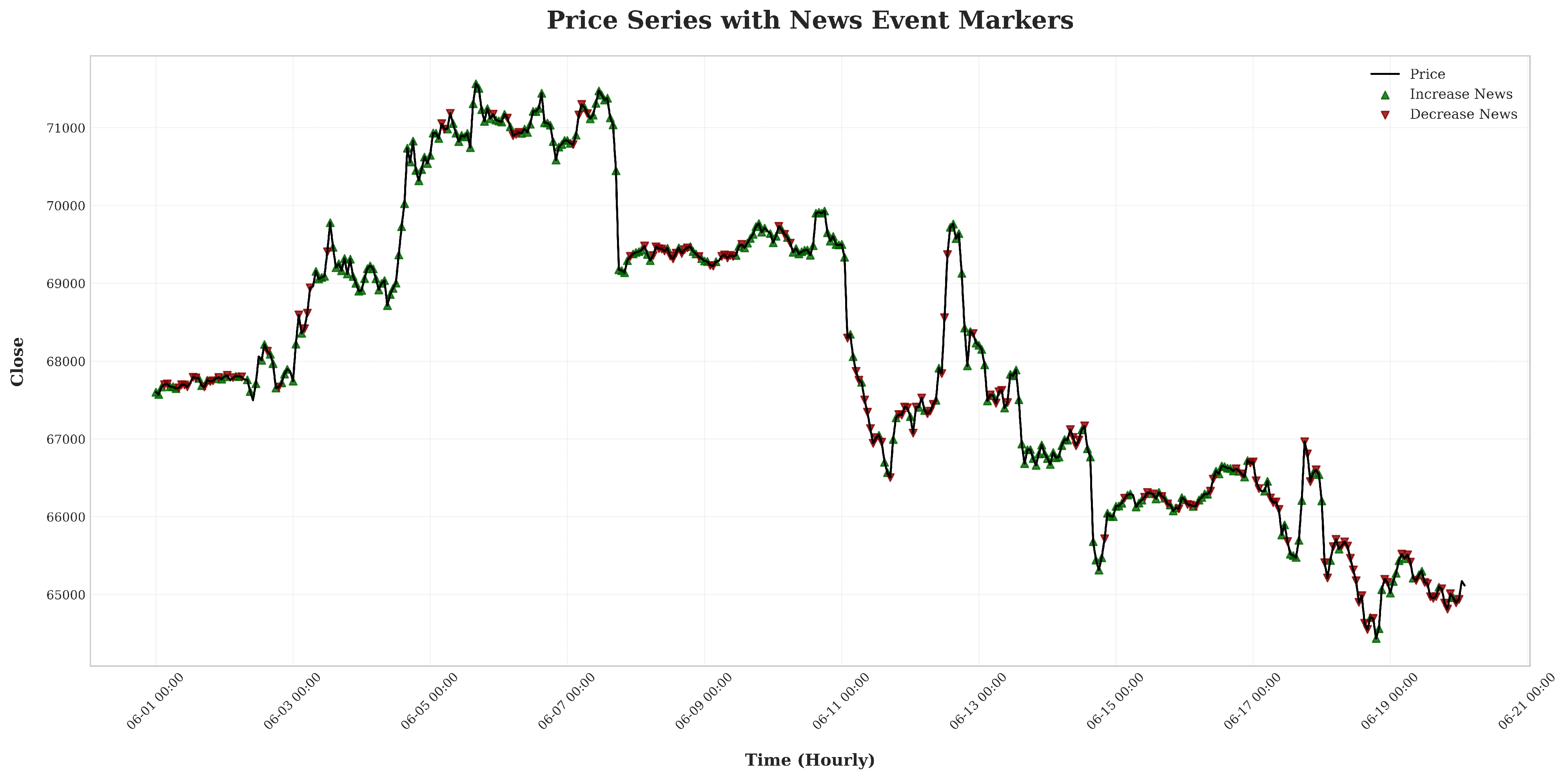}
		\caption{Hourly Bitcoin price movements from 1-20 June 2024 with annotated news events.}
		\label{hourly}
	\end{figure*}
	
	Figures~\ref{minutely} and~\ref{hourly} illustrate Bitcoin price movements at minute-level and hourly intervals, annotated with corresponding news events. For clarity and conciseness, only two representative time intervals are presented. Additional timestamp-based visualizations can be reproduced using the accompanying GitHub implementation; however, empirical observations indicate that the remaining intervals exhibit behavior consistent with the presented figures, without significant qualitative differences.
	
	The analysis based on the DeepSeek model suggests that the immediate impact of news on short-term price dynamics is not clearly discernible. Price fluctuations do not consistently align with the timing of news releases, and no stable pattern emerges to indicate a direct causal relationship between specific news events and short-term market reactions.
	
	These findings suggest that, within short temporal windows, the influence of news on cryptocurrency price volatility is either inherently limited or dominated by competing market forces. Moreover, even if such an influence exists, the corresponding impact timeframe cannot be reliably identified through visual inspection alone.
	
	\subsection{Quantitative Price-News Analysis}
	\label{subsec:quantitative_analysis_experiments}
	Building on the labeled dataset constructed in Section~\ref{subsubsec:quantitative_analysis_via_classification}, this subsection presents a quantitative analysis of the relationship between news-driven signals and Bitcoin price movements. The experiments were conducted using data spanning from \texttt{2024-01-01} to \texttt{2025-01-01}.
	 This analysis further evaluates how factors including language model architecture, news timeframe, sentiment impact, and data source influence the efficacy of news-derived information in forecasting cryptocurrency price trends.

\subsubsection{Effect of Language Model}

\begin{figure}
	\centering
	\includegraphics[height=5cm,width=7cm]{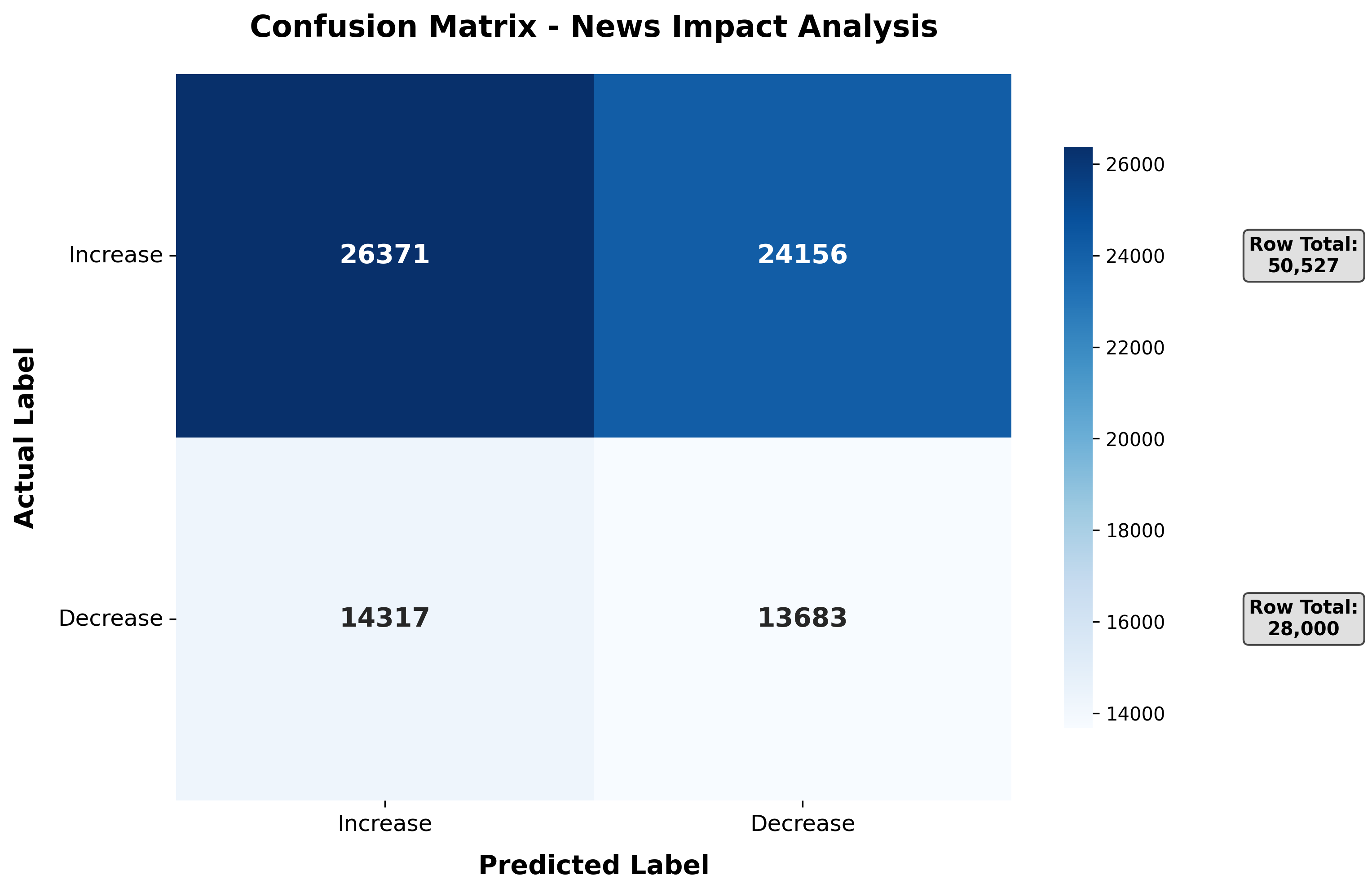}
	\caption{Confusion matrix of DeepSeek for one-hour Bitcoin price direction prediction.}
	\label{confusion_matrix_deepseek}
\end{figure}

\begin{table}
	\centering
	\caption{Classification performance of DeepSeek for one-hour Bitcoin price direction prediction.}
	\label{weighted_evaluation_deepseek}
	\renewcommand{\arraystretch}{1.2}
	\small
	\begin{tabular}{>{\bfseries\centering\arraybackslash}m{2.5cm}
			*{3}{>{\centering\arraybackslash}m{1.4cm}}}
		\toprule
		Class & Precision & Recall & F1-score \\
		\midrule
		Increase      & 64.81 & 52.19 & 57.82 \\
		Decrease      & 36.16 & 48.87 & 41.57 \\
		\midrule
		Macro Avg.    & 50.49 & 50.53 & 49.69 \\
		Weighted Avg. & 54.60 & 51.01 & 52.03 \\
		\midrule
		Accuracy          & \multicolumn{3}{c}{51.01\%} \\
		Cohen's $\kappa$  & \multicolumn{3}{c}{0.0098} \\
		\bottomrule
	\end{tabular}
\end{table}

\begin{figure}
	\centering
	\includegraphics[height=5cm,width=7cm]{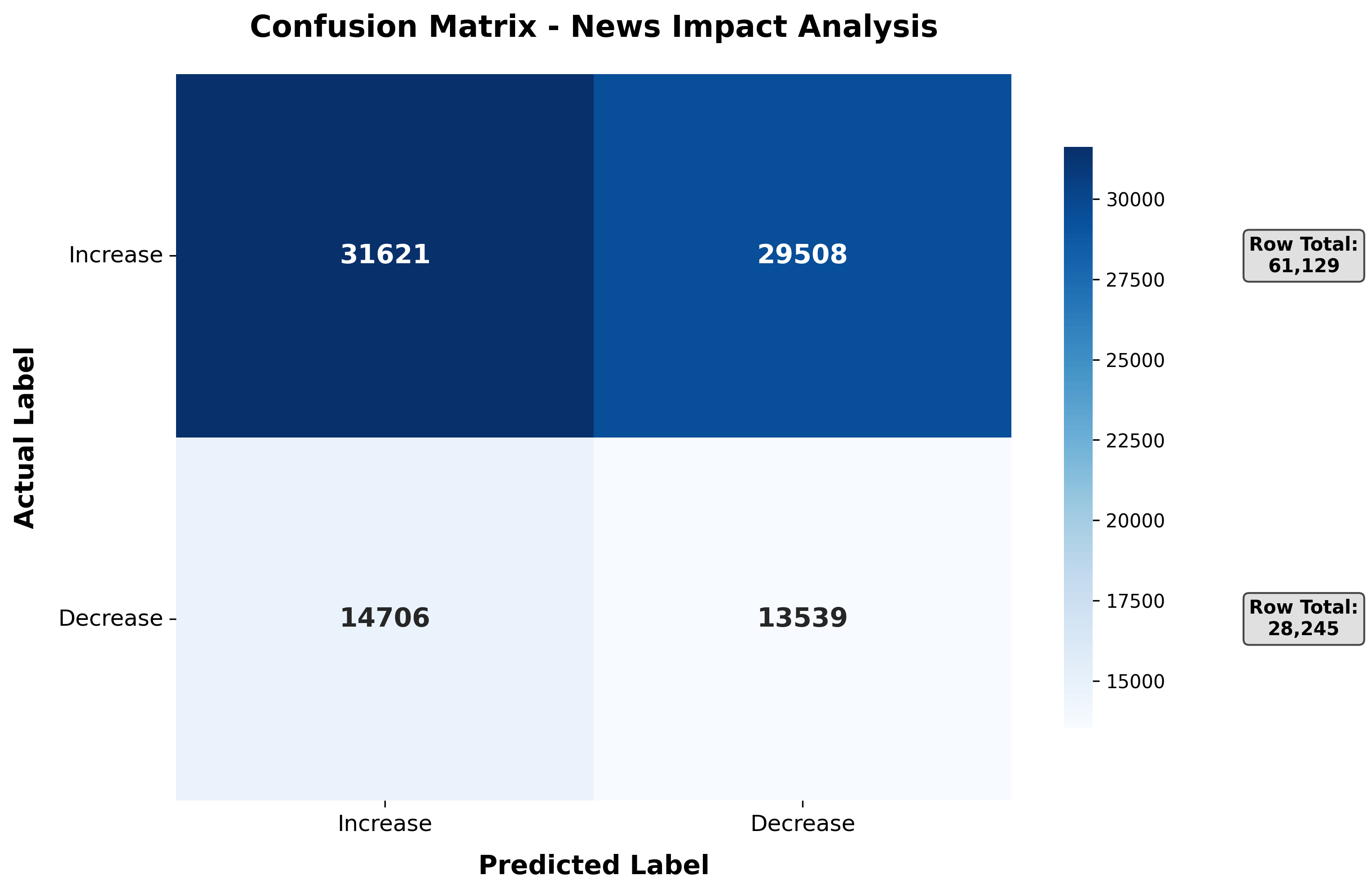}
	\caption{Confusion matrix of LLaMA for one-hour Bitcoin price direction prediction.}
	\label{confusion_matrix_llama}
\end{figure}

\begin{table}
	\centering
	\caption{Classification performance of LLaMA for one-hour Bitcoin price direction prediction.}
	\label{weighted_evaluation_llama}
	\renewcommand{\arraystretch}{1.2}
	\small
	\begin{tabular}{>{\bfseries\centering\arraybackslash}m{2.5cm}
			*{3}{>{\centering\arraybackslash}m{1.4cm}}}
		\toprule
		Class & Precision & Recall & F1-score \\
		\midrule
		Increase      & 68.26 & 51.73 & 58.85 \\
		Decrease      & 31.45 & 47.93 & 37.98 \\
		\midrule
		Macro Avg.    & 49.85 & 49.83 & 48.42 \\
		Weighted Avg. & 56.62 & 50.53 & 52.26 \\
		\midrule
		Accuracy          & \multicolumn{3}{c}{50.53\%} \\
		Cohen's $\kappa$  & \multicolumn{3}{c}{-0.0030} \\
		\bottomrule
	\end{tabular}
\end{table}

This subsection evaluates whether the choice of language model 
influences the predictive utility of news-derived sentiment for 
short-term Bitcoin price direction. To isolate the effect of model 
architecture, sentiment extraction was performed separately using 
DeepSeek and LLaMA, while all other experimental settings were held 
constant. Consistent with the findings from the prediction horizon 
analysis, the forecasting horizon was fixed at one hour. Model 
performance is assessed using confusion matrices and standard 
classification metrics, including precision, recall, F1-score, 
accuracy, and Cohen's $\kappa$.

For DeepSeek, the confusion matrix indicates 26,371 correctly 
identified increase movements and 13,683 correctly identified 
decrease movements, accompanied by 24,156 increase movements 
misclassified as decreases and 14,317 decrease movements 
misclassified as increases, across a total of 78,527 evaluated 
instances. As reported in 
Table~\ref{weighted_evaluation_deepseek}, DeepSeek achieves an 
overall accuracy of 51.01\% with Cohen's $\kappa = 0.0098$. 
Although the accuracy slightly exceeds the 50\% threshold, the 
near-zero $\kappa$ coefficient indicates negligible agreement 
beyond chance, suggesting that the predictive contribution of 
DeepSeek-derived sentiment remains extremely limited in practical 
terms.

A notable asymmetry emerges across the two directional classes. 
For the Increase class, DeepSeek achieves a precision of 64.81\%, 
a recall of 52.19\%, and an F1-score of 57.82\%. In contrast, the 
Decrease class records weaker performance, with a precision of 
36.16\%, recall of 48.87\%, and an F1-score of 41.57\%. This 
pattern suggests a directional bias toward upward price predictions. 
However, the comparatively stronger performance for the Increase 
class is likely influenced by the predominance of upward price 
movements in the dataset rather than reflecting genuinely stronger 
predictive capability. Consequently, DeepSeek demonstrates reduced 
sensitivity in identifying downward market movements.

To examine whether this behavior is model-specific or 
architecture-dependent, the same analysis was repeated using 
LLaMA-derived sentiment.

LLaMA exhibits a similar but slightly more pronounced imbalance. 
Its confusion matrix reports 31,621 correctly identified increase 
movements and 13,539 correctly identified decrease movements, 
alongside 29,508 increase movements misclassified as decreases and 
14,706 decrease movements misclassified as increases. As shown in 
Table~\ref{weighted_evaluation_llama}, LLaMA achieves an overall 
accuracy of 50.53\%, marginally below DeepSeek, with Cohen's 
$\kappa = -0.0030$. The negative $\kappa$ value indicates that 
agreement with actual market direction remains effectively 
indistinguishable from random assignment, reinforcing the limited 
predictive utility of LLaMA-derived sentiment.

At the class level, LLaMA produces a higher precision for the 
Increase class (68.26\%) than DeepSeek but at the expense of a 
substantially weaker performance for Decrease predictions. The 
Decrease class records a precision of only 31.45\% and an 
F1-score of 37.98\%, compared with 36.16\% and 41.57\% under 
DeepSeek. Similarly, macro-averaged metrics remain low, with macro 
precision, recall, and F1-score reaching only 49.85\%, 49.83\%, 
and 48.42\%, respectively. Although LLaMA achieves a weighted 
F1-score of 52.26\%, slightly exceeding DeepSeek's 52.03\%, this 
improvement is largely attributable to stronger performance on the 
dominant Increase class rather than balanced predictive capability.

Comparing the two models reveals no meaningful evidence that model 
architecture materially improves the predictive utility of 
news-derived sentiment for short-term Bitcoin forecasting. While 
DeepSeek demonstrates slightly better overall agreement with actual 
price direction, as reflected by its positive $\kappa$, LLaMA exhibits a stronger tendency toward predicting upward movements but weaker performance in identifying price declines. In both cases, macro-level metrics remain close to balanced random performance, indicating that replacing one language model with another does not fundamentally overcome the limited predictive signal contained in news sentiment for one-hour Bitcoin price direction prediction.

\subsubsection{Evaluation Using Fully Consistent Samples}

\begin{figure}
	\centering
	\includegraphics[height=5cm,width=7cm]{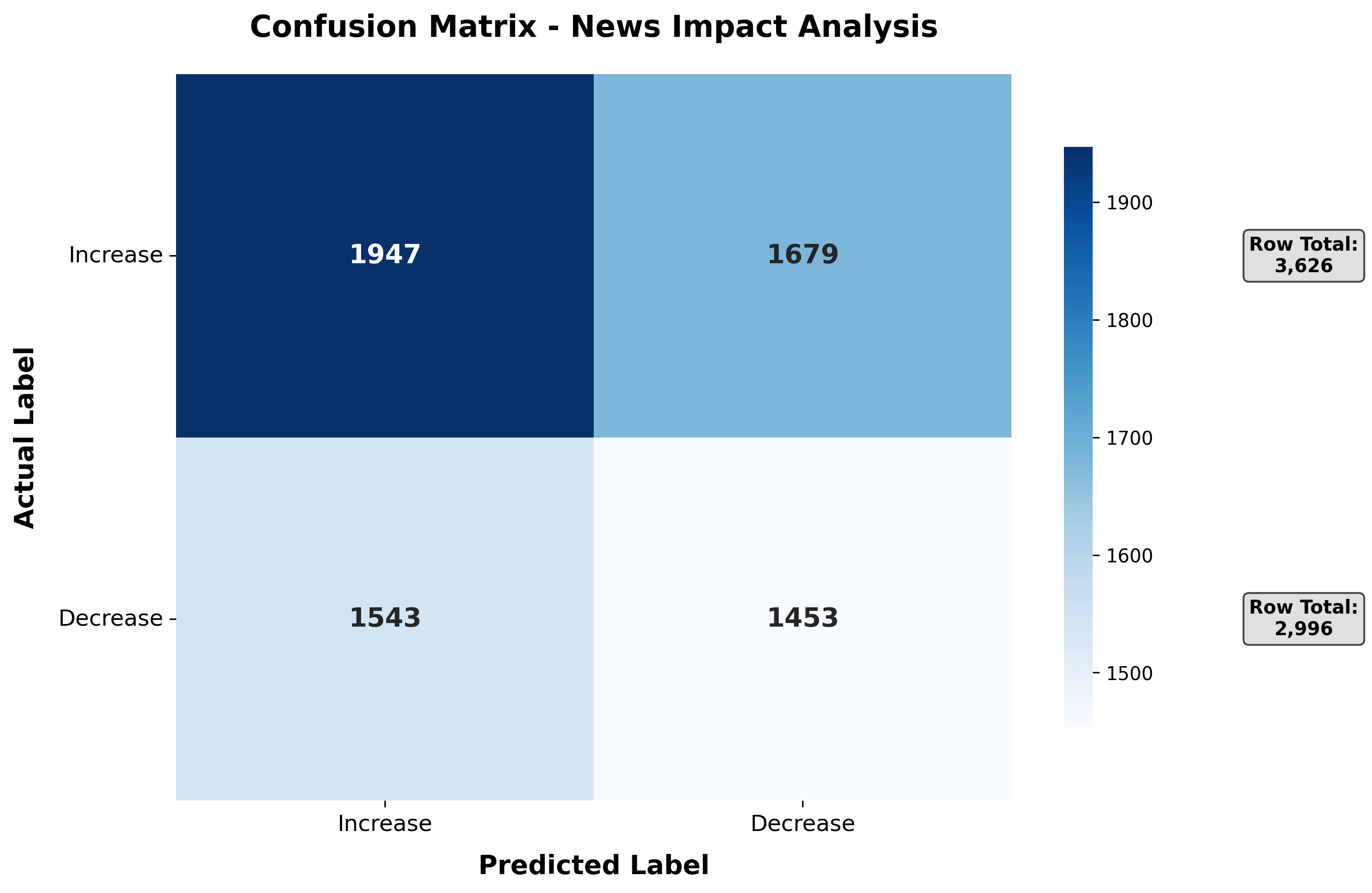}
	\caption{Confusion matrix for news-based Bitcoin direction prediction using fully consistent samples where DeepSeek and LLaMA produce identical sentiment outputs (one-hour horizon, $N=6{,}622$).}
	\label{confusion_matrix_merged}
\end{figure}

\begin{table}
	\centering
	\caption{Classification performance of news-based Bitcoin direction prediction on fully consistent samples where DeepSeek and LLaMA agree on sentiment extraction (one-hour horizon, $N=6{,}622$).}
	\label{weighted_evaluation_no_model_effect}
	\renewcommand{\arraystretch}{1.2}
	\small
	\begin{tabular}{>{\bfseries\centering\arraybackslash}m{2.5cm}
			*{3}{>{\centering\arraybackslash}m{1.4cm}}}
		\toprule
		Class & Precision & Recall & F1-score \\
		\midrule
		Increase      & 55.79 & 53.70 & 54.72 \\
		Decrease      & 46.39 & 48.50 & 47.42 \\
		\midrule
		Macro Avg.    & 51.09 & 51.10 & 51.07 \\
		Weighted Avg. & 51.54 & 51.34 & 51.42 \\
		\midrule
		Accuracy          & \multicolumn{3}{c}{51.34\%} \\
		Cohen's $\kappa$  & \multicolumn{3}{c}{0.0218} \\
		\bottomrule
	\end{tabular}
\end{table}

In this section, we assess the predictive performance of the news-based 
framework independently of language model variation. To isolate the 
intrinsic signal contained in the extracted news features, we construct 
a fully consistent subset of the data, retaining only those samples for 
which DeepSeek and LLaMA produce identical outputs. These samples share 
the same news identifiers and identical values for the \texttt{impact-status}, \texttt{impact-timeframe}, and \texttt{impact-score} attributes, ensuring that sentiment extraction is fully aligned across models. After filtering, the resulting dataset consists of 6,622 news instances.

The confusion matrix in Figure~\ref{confusion_matrix_merged} and the corresponding 
metrics in Table~\ref{weighted_evaluation_no_model_effect} indicate that, even 
under strict agreement filtering, predictive performance remains only marginally 
above chance level. The model achieves an overall accuracy of 51.34\% with 
Cohen's $\kappa = 0.0218$, suggesting only slight agreement beyond chance. 
Compared to the heterogeneous-model setting, the improvement is negligible, 
and $\kappa$ remains very low, confirming weak predictive signal strength.

At the class level, performance is relatively balanced. The Increase class 
achieves a precision of 55.79\%, recall of 53.70\%, and F1-score of 54.72\%, 
while the Decrease class yields 46.39\%, 48.50\%, and 47.42\%, respectively. 
The reduced asymmetry compared to the previous subsection suggests that part 
of the directional bias originates from inconsistencies between language models 
rather than the underlying news signal.

The macro-averaged metrics closely align with weighted averages, indicating 
limited influence of class imbalance in this filtered subset. Despite a slightly 
different class distribution relative to the full dataset, overall performance 
remains stable, reinforcing the robustness of the observed behavior under 
agreement-based filtering.

Overall, these results complement the findings from the previous 
language-model comparison. While earlier experiments suggested minor 
differences between DeepSeek and LLaMA, the current analysis shows that 
when both models agree, predictive performance does not materially 
improve. This indicates that the primary limitation lies not in model 
choice, but in the weak and noisy relationship between news sentiment 
signals and short-term Bitcoin price direction.

From this point onward, all subsequent analyses are conducted on this filtered 
subset of 6,622 news instances, where both models produce consistent sentiment 
outputs. This constraint reduces extraction variability and enables evaluation 
focused on the underlying news signal in a controlled, model-consistent setting.

\subsubsection{Effect of Prediction Horizon}

\begin{table*}
	\centering
	\caption{Performance of the news-impact classifier across 24 prediction horizons}
	\label{news_analysis_multiple_steps}
	\renewcommand{\arraystretch}{1.3}
	\small
	\begin{tabular}{>{\bfseries}ccccc}
		\toprule
		Pred Horizon & Weighted Recall & Weighted Precision & Weighted F1-score & Cohen's $\kappa$ \\
		\midrule
		1  & 51.34 & 51.54 & 51.42 & 0.0218 \\
		2  & 51.12 & 51.36 & 51.20 & 0.0182 \\
		3  & 50.86 & 51.09 & 50.95 & 0.0129 \\
		4  & 50.98 & 51.17 & 51.06 & 0.0145 \\
		5  & 50.80 & 50.98 & 50.87 & 0.0106 \\
		6  & 50.62 & 50.82 & 50.70 & 0.0074 \\
		7  & 50.74 & 50.92 & 50.81 & 0.0094 \\
		8  & 50.21 & 50.38 & 50.28 & -0.0015 \\
		9  & 50.12 & 50.22 & 50.19 & -0.0048 \\
		10 & 49.95 & 50.13 & 50.13 & -0.0064 \\
		11 & 50.23 & 50.43 & 50.30 & -0.0005 \\
		12 & 50.44 & 50.59 & 50.50 & 0.0028 \\
		13 & 50.39 & 50.54 & 50.45 & 0.0018 \\
		14 & 50.80 & 50.92 & 50.85 & 0.0094 \\
		15 & 50.39 & 50.52 & 50.45 & 0.0014 \\
		16 & 50.51 & 50.63 & 50.56 & 0.0036 \\
		17 & 50.39 & 50.50 & 50.44 & 0.0010 \\
		18 & 50.14 & 50.25 & 50.19 & -0.0040 \\
		19 & 50.32 & 50.42 & 50.36 & -0.0006 \\
		20 & 50.32 & 50.42 & 50.36 & -0.0007 \\
		21 & 50.36 & 50.48 & 50.41 & 0.0006 \\
		22 & 50.18 & 50.29 & 50.23 & -0.0033 \\
		23 & 50.21 & 50.31 & 50.26 & -0.0028 \\
		24 & 50.15 & 50.24 & 50.19 & -0.0043 \\
		\bottomrule
		\multicolumn{5}{l}{%
			\footnotesize $^{*}$Accuracy equals weighted recall in binary 
			classification and is visualized in 
			Figure~\ref{n-future-impact}.}
	\end{tabular}
\end{table*}

\begin{figure*}
	\centering
	\includegraphics[height=9cm,width=17cm]{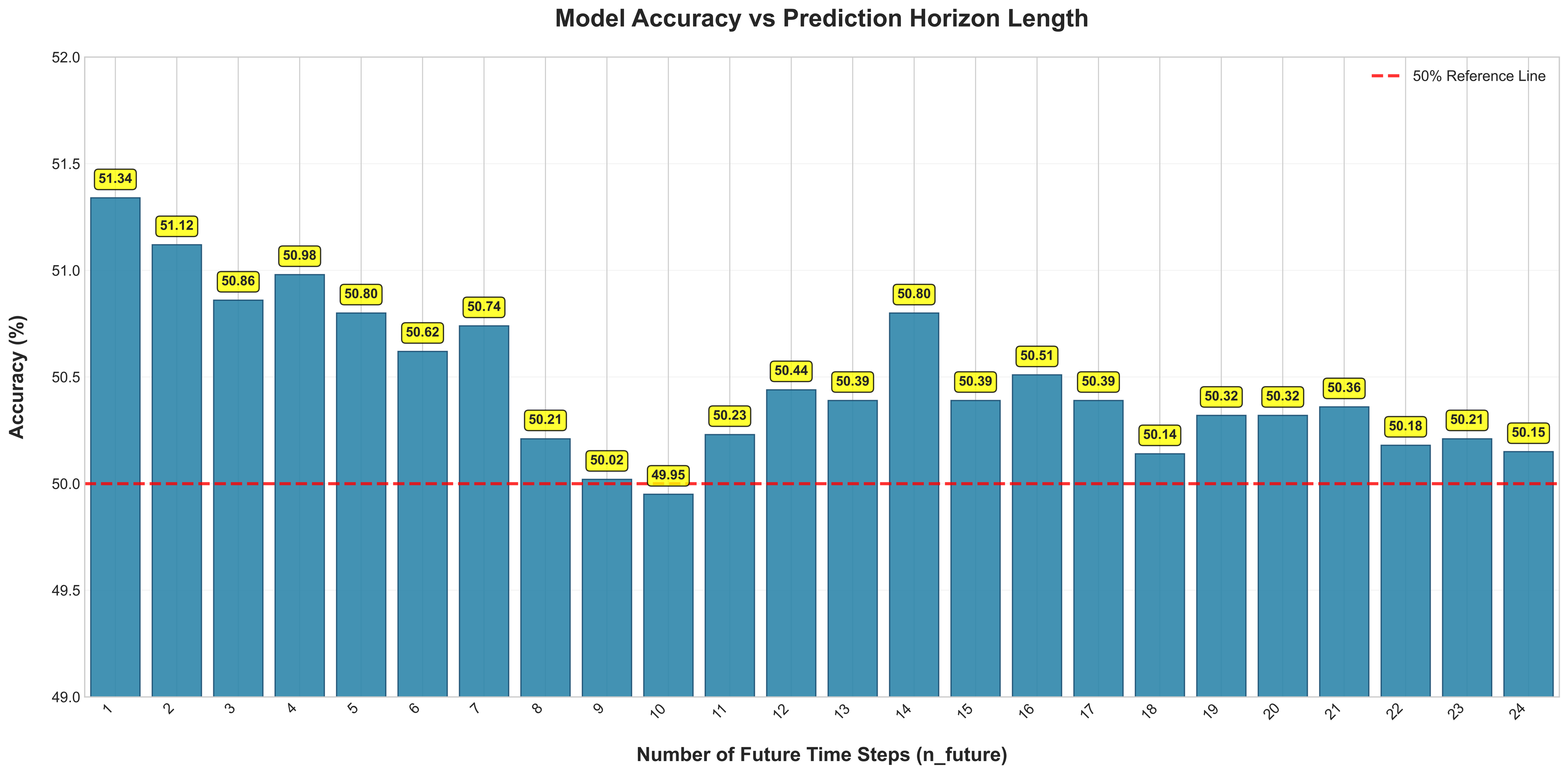}
	\caption{Accuracy of the news-impact classifier across 24 prediction horizons.}
	\label{n-future-impact}
	\centering
\end{figure*}

In this experiment, we evaluate the sensitivity of the news-based classification framework to different prediction horizons ranging from 1 to 24 steps ahead. Table~\ref{news_analysis_multiple_steps} reports weighted precision, recall, F1-score, and Cohen's $\kappa$ across all horizons, while Figure~\ref{n-future-impact} illustrates the corresponding accuracy trajectory.

Overall, predictive performance remains highly stable across all horizons. Weighted precision, recall, and F1-score fluctuate narrowly around 50--51\%, with no monotonic trend as the forecasting horizon increases. The best performance is observed at horizon 1, after which only minor stochastic fluctuations occur, indicating that extending the prediction horizon does not introduce additional exploitable predictive structure.

A similar pattern is observed for Cohen's $\kappa$, which decreases from a small positive value at short horizons (0.0218 at horizon 1) to values fluctuating around zero, with occasional negative realizations at longer horizons. This indicates that agreement beyond chance rapidly deteriorates with increasing horizon length and ultimately converges to a level statistically indistinguishable from random classification, with no evidence of horizon-dependent predictive signal emergence.

Taken together with the previous subsections, these findings reinforce a consistent conclusion: predictive performance is not materially influenced by the choice of language model, agreement filtering, or forecasting horizon. Instead, the weak and noisy relationship between news-derived sentiment and Bitcoin price direction persists across all evaluated configurations. 

Overall, the results indicate that the extracted news signal does not exhibit meaningful temporal persistence for directional forecasting within a 24-step horizon, as performance remains effectively indistinguishable from chance across all settings.

\subsubsection{Effect of News Timeframe}

\begin{table*}
	\centering
	\caption{Performance of the news-impact classifier restricted to short-term impact news items across 24 prediction horizons.}
	\label{news_analysis_short_term}
	\renewcommand{\arraystretch}{1.3}
	\small 
	\begin{tabular}{>{\bfseries}ccccc}
		\toprule
		Pred Horizon & Weighted Recall & Weighted Precision & Weighted F1-score & Cohen's $\kappa$ \\
		\midrule
		1  & 50.90 & 51.02 & 50.88 & 0.0194 \\
		2  & 50.69 & 50.80 & 50.68 & 0.0150 \\
		3  & 50.50 & 50.61 & 50.49 & 0.0113 \\
		4  & 50.48 & 50.61 & 50.47 & 0.0111 \\
		5  & 50.24 & 50.37 & 50.22 & 0.0064 \\
		6  & 49.98 & 50.10 & 49.97 & 0.0010 \\
		7  & 50.17 & 50.30 & 50.15 & 0.0050 \\
		8  & 49.52 & 49.64 & 49.49 & -0.0080 \\
		9  & 49.22 & 49.34 & 49.21 & -0.0142 \\
		10 & 49.03 & 49.15 & 49.02 & -0.0179 \\
		11 & 49.43 & 49.54 & 49.42 & -0.0101 \\
		12 & 49.53 & 49.66 & 49.51 & -0.0077 \\
		13 & 49.45 & 49.57 & 49.43 & -0.0094 \\
		14 & 49.88 & 50.02 & 49.85 & -0.0006 \\
		15 & 49.52 & 49.65 & 49.49 & -0.0079 \\
		16 & 49.62 & 49.76 & 49.59 & -0.0057 \\
		17 & 49.62 & 49.77 & 49.58 & -0.0056 \\
		18 & 49.38 & 49.52 & 49.34 & -0.0105 \\
		19 & 49.55 & 49.70 & 49.51 & -0.0069 \\
		20 & 49.55 & 49.70 & 49.51 & -0.0069 \\
		21 & 49.60 & 49.75 & 49.57 & -0.0060 \\
		22 & 49.48 & 49.63 & 49.44 & -0.0083 \\
		23 & 49.50 & 49.65 & 49.45 & -0.0079 \\
		24 & 49.45 & 49.60 & 49.40 & -0.0088 \\
		\bottomrule
		\multicolumn{5}{l}{%
		\footnotesize $^{*}$Accuracy equals weighted recall in binary 
		classification and is visualized in 
		Figure~\ref{short-term}.}
	\end{tabular}
\end{table*}

\begin{figure*}
	\centering
	\includegraphics[height=8cm,width=17cm]{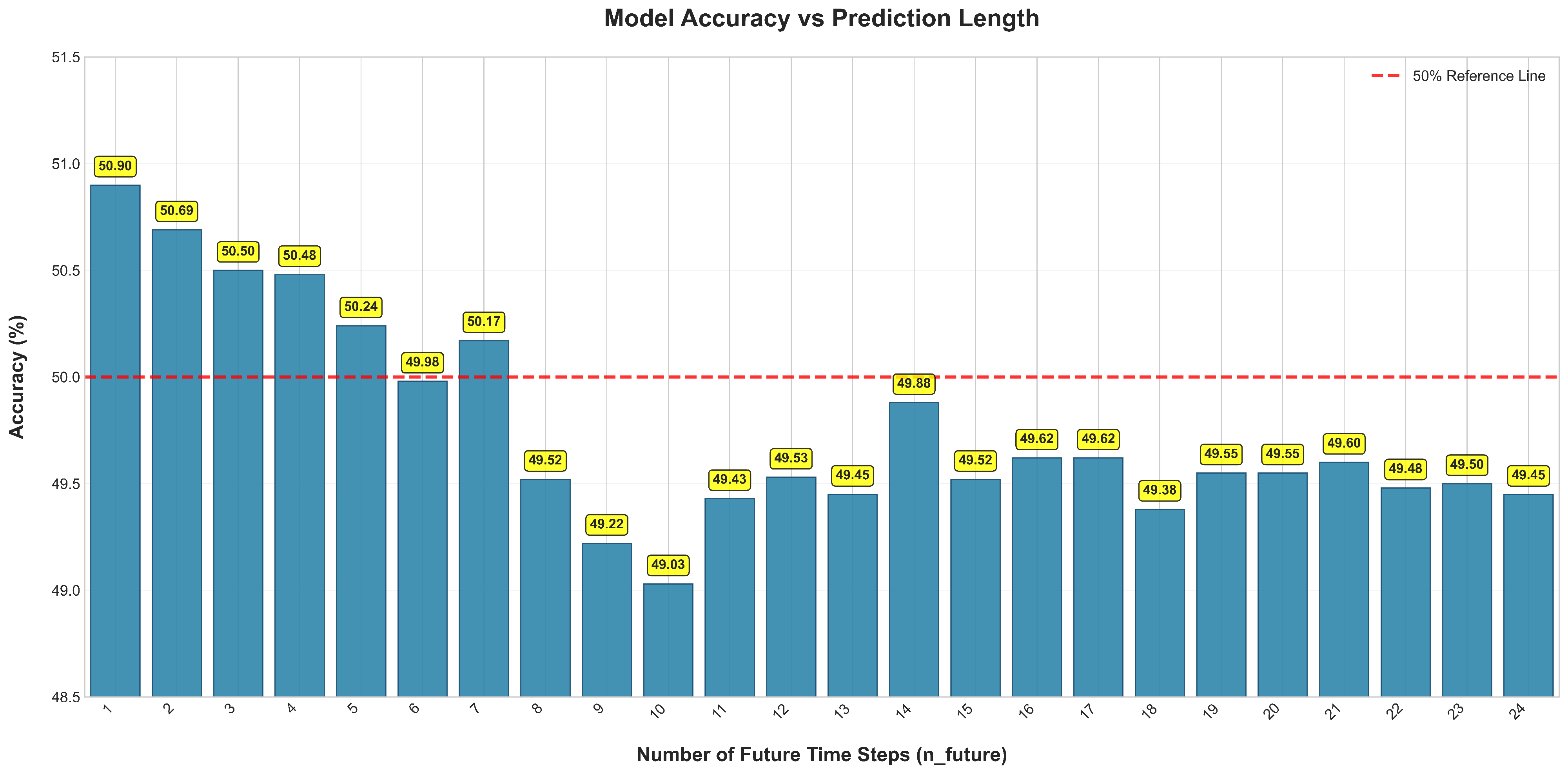}
	\caption{Accuracy of the news-impact classifier restricted to short-term impact news items across prediction horizons.}
	\label{short-term}
	\centering
\end{figure*}

In this experiment, we examine whether restricting the dataset to news items classified as short-term impact events improves predictive performance. Filtering is based on the LLM-assigned \texttt{impact-timeframe} attribute, retaining only news items expected to influence market dynamics within a short temporal window. The underlying hypothesis is that aligning the temporal relevance of news with the short-horizon nature of Bitcoin price movements may improve directional predictability. Table~\ref{news_analysis_short_term} summarizes predictive performance under short-term news filtering across 24 prediction horizons, while Figure~\ref{short-term} illustrates the corresponding accuracy trajectory.

However, the empirical evidence does not support this hypothesis. Across all prediction horizons, performance remains consistently close to chance level, with weighted precision, recall, and F1-score fluctuating narrowly around 49--51\%. No systematic improvement is observed relative to the unrestricted setting reported in previous subsections.

At horizon~1, the filtered model achieves weighted recall of 50.90\%, weighted precision of 51.02\%, and weighted F1-score of 50.88\%, compared with 51.34\%, 51.54\%, and 51.42\%, respectively, in the full dataset experiment. Cohen's $\kappa$ also decreases slightly from 0.0218 to 0.0194. Although the magnitude of these differences is small, the results consistently indicate that restricting the analysis to short-term news does not improve predictive performance.

A similar pattern emerges across longer horizons, where Cohen's $\kappa$ rapidly declines toward zero and becomes negative in multiple cases. This suggests that agreement beyond chance is not sustained and that predictive structure weakens under temporal filtering. Rather than improving signal quality, restricting the dataset to short-term news appears to reduce informational diversity without introducing additional predictive value.

Overall, these findings reinforce the conclusions of the previous subsection: LLM-based temporal filtering does not enhance forecasting performance. The absence of consistent improvement across prediction horizons suggests that temporal relevance labels extracted from news content do not translate into measurable predictive advantage for short-horizon Bitcoin direction forecasting.

\subsubsection{Effect of High-Impact News}
\begin{table*}
	\centering
	\caption{Performance of the news-impact classifier restricted to high-impact news items with LLM-assigned impact scores above 8 across 24 prediction horizons.}
	\label{news_analysis_impact_score}
	\renewcommand{\arraystretch}{1.3}
	\small 
	\begin{tabular}{>{\bfseries}ccccc}
		\toprule
		Pred Horizon & Weighted Recall & Weighted Precision & Weighted F1-score & Cohen's $\kappa$ \\
		\midrule
		1  & 48.79 & 65.46 & 53.58 & -0.0320 \\
		2  & 48.23 & 65.53 & 53.04 & -0.0297 \\
		3  & 45.91 & 63.85 & 50.88 & -0.0611 \\
		4  & 46.19 & 63.68 & 51.17 & -0.0658 \\
		5  & 45.91 & 63.45 & 50.91 & -0.0702 \\
		6  & 46.00 & 63.90 & 50.97 & -0.0604 \\
		7  & 47.03 & 64.47 & 51.93 & -0.0504 \\
		8  & 46.75 & 64.34 & 51.67 & -0.0525 \\
		9  & 46.00 & 64.21 & 50.94 & -0.0536 \\
		10 & 45.54 & 63.89 & 50.50 & -0.0593 \\
		11 & 46.75 & 64.24 & 51.67 & -0.0548 \\
		12 & 46.19 & 63.47 & 51.18 & -0.0704 \\
		13 & 46.84 & 63.87 & 51.79 & -0.0632 \\
		14 & 47.77 & 64.29 & 52.66 & -0.0561 \\
		15 & 47.49 & 64.27 & 52.39 & -0.0559 \\
		16 & 47.40 & 63.62 & 52.33 & -0.0706 \\
		17 & 47.86 & 63.93 & 52.75 & -0.0647 \\
		18 & 47.86 & 64.03 & 52.75 & -0.0623 \\
		19 & 48.51 & 64.31 & 53.35 & -0.0573 \\
		20 & 48.51 & 64.21 & 53.35 & -0.0596 \\
		21 & 48.70 & 64.19 & 53.52 & -0.0605 \\
		22 & 48.98 & 64.31 & 53.77 & -0.0583 \\
		23 & 48.70 & 64.29 & 53.52 & -0.0582 \\
		24 & 48.98 & 64.21 & 53.77 & -0.0607 \\
		\bottomrule
		\multicolumn{5}{l}{%
		\footnotesize $^{*}$Accuracy equals weighted recall in binary classification and is visualized in Figure~\ref{impact-score}.}
	\end{tabular}
\end{table*}

\begin{figure*}
	\centering
	\includegraphics[height=8cm,width=17cm]{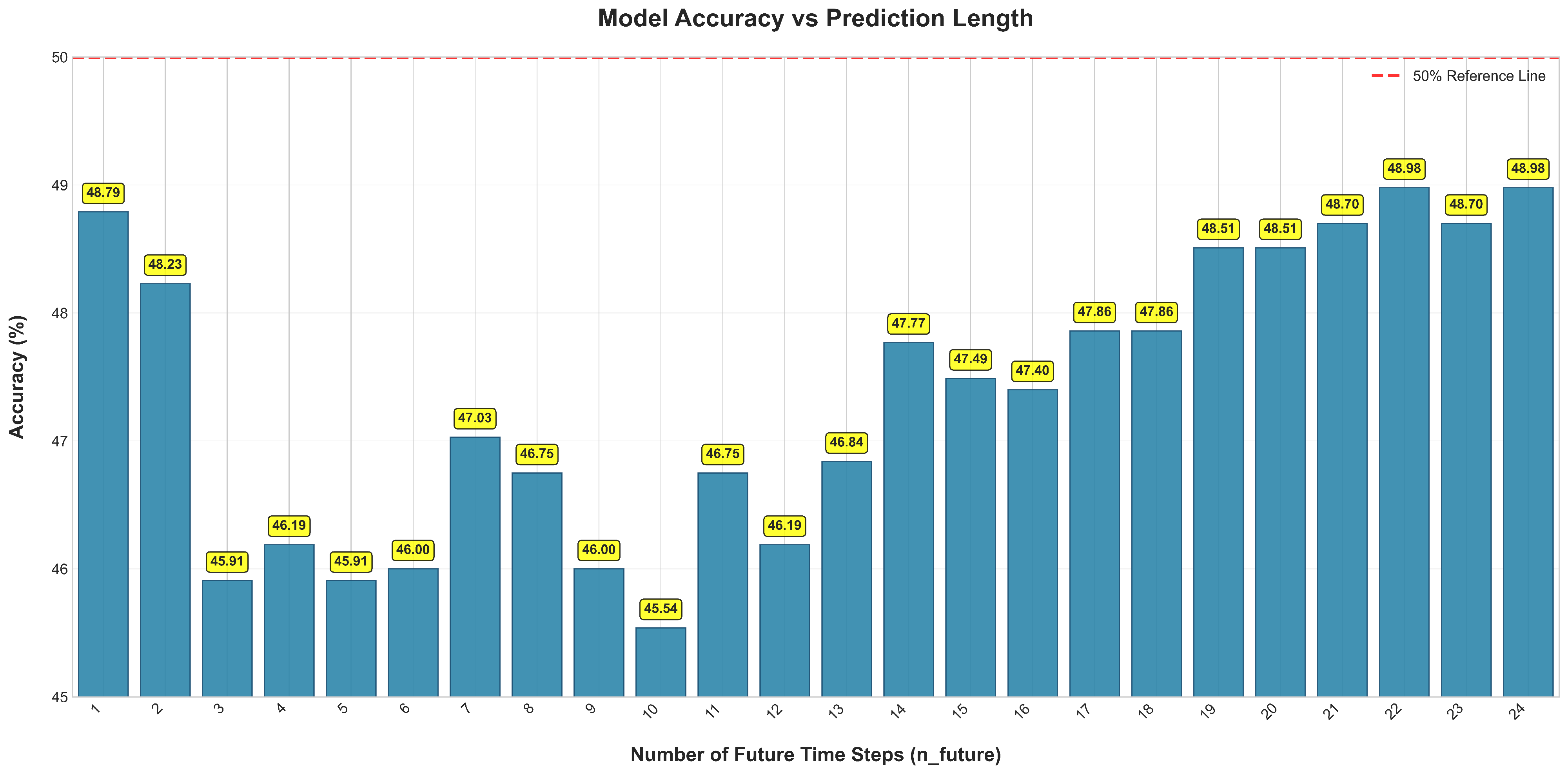}
	\caption{Accuracy of the news-impact classifier restricted to high-impact news items with LLM-assigned impact scores above 8 across prediction horizons.}
	\label{impact-score}
	\centering
\end{figure*}

In this experiment, we evaluate whether restricting the analysis to 
high-impact news events improves predictive performance. Filtering is 
performed using the LLM-assigned \texttt{impact-score}, which ranges 
from 0 to 10 and represents the estimated magnitude of a news item's 
expected influence on Bitcoin price movements. Only news items with 
impact scores greater than 8 are retained under the assumption that 
stronger market-relevant events may contain more informative 
directional signals.

Table~\ref{news_analysis_impact_score} reports weighted precision, 
recall, F1-score, and Cohen's $\kappa$ across 24 prediction horizons, 
while Figure~\ref{impact-score} visualizes the corresponding accuracy 
trajectory. Contrary to expectations, the empirical results do not 
indicate improved predictive performance. Across all horizons, weighted 
recall remains relatively low, fluctuating between approximately 
46--49\%, whereas weighted precision remains consistently high at 
roughly 63--65\%. Although weighted F1-score remains near 50--54\%, 
Cohen's $\kappa$ is uniformly negative, ranging from approximately 
$-0.03$ to $-0.07$.

This divergence between standard classification metrics and 
$\kappa$ is particularly informative. While the relatively high 
precision values may initially suggest stronger predictive quality, 
the consistently negative $\kappa$ values indicate agreement with 
true market direction that is worse than expected by chance after 
accounting for baseline class probabilities. In other words, the 
apparent improvement in precision does not translate into meaningful 
predictive utility and instead reflects a directional prediction bias 
within the filtered subset.

Compared with previous experiments, the high-impact filtering strategy 
produces the weakest agreement with actual Bitcoin price movements. 
Where earlier settings yielded near-zero and occasionally positive 
$\kappa$ values, restricting the analysis to high-impact events results 
in consistently negative agreement across all prediction horizons.

Overall, the results indicate that LLM-assigned impact scores do not 
provide an effective mechanism for isolating more predictable news 
events. Rather than strengthening the predictive signal, restricting 
the dataset to high-impact items appears to amplify directional bias 
while reducing agreement with realized Bitcoin price movements.

\subsubsection{Effect of News Source}

Unlike the previous experiments, which evaluated predictive performance across multiple forecasting horizons and filtering strategies, this analysis focuses on the one-step prediction horizon using all available news items without additional filtering. To ensure comprehensive source coverage, the evaluation retains all news instances and uses \texttt{DeepSeek}-derived sentiment outputs over the observation period spanning January~1,~2024 to January~1,~2025. Table~\ref{news_source_evaluation} presents a comparative evaluation of Bitcoin price prediction performance across individual news providers, reporting source-level weighted classification metrics and Cohen's~$\kappa$. The objective is to assess whether the origin of news content influences the directional predictive utility of LLM-derived sentiment signals.

The results reveal substantial heterogeneity across sources, with Cohen's $\kappa$ ranging from $-0.1383$ (coinnounce) to $+0.1176$ (bitdegree). This indicates that source identity is a meaningful determinant of predictive reliability and represents the dominant source of variation observed among all examined experimental factors, exceeding the effects of prediction horizon, filtering strategy, and language model configuration.

Among sources with sufficient sample sizes (total samples $\geq 100$), three providers exhibit the highest $\kappa$ values: bitdegree ($\kappa = 0.1176$, $n = 194$), cryptoknowmics ($\kappa = 0.0956$, $n = 294$), and coinpaprika ($\kappa = 0.0912$, $n = 441$). These sources achieve weighted recall values of 56.70\%, 55.78\%, and 56.24\% respectively, alongside weighted precision between 59\% and 65\%, indicating relatively more informative directional structure compared to other providers. However, even in these cases, $\kappa$ remains in the slight agreement range, far from levels associated with strong predictive performance.

In contrast, several high-volume and widely cited sources, including cointelegraph ($\kappa = -0.0010$, $n = 2094$), coindesk ($\kappa = 0.0072$, $n = 1861$), and bitcoin.com ($\kappa = -0.0007$, $n = 2426$), exhibit near-zero agreement with true market direction despite extensive coverage. This suggests that publication volume or market prominence does not translate into predictive utility.

A notable pattern is the divergence between weighted precision and Cohen's $\kappa$ across multiple sources. For example, bitcoinmagazine achieves a weighted precision of 80.36\% yet only $\kappa = 0.0034$, while huobi and blockworks show similarly high precision (84.16\% and 64.80\%) but negative $\kappa$ values. This reflects a systematic prediction bias toward the majority class, where elevated precision arises from over-prediction of upward movements rather than genuine directional skill. Accordingly, $\kappa$ provides a more reliable indicator of predictive agreement than F1-score or precision in this setting.

Sources with very small sample sizes (e.g., krakenblog, ethereumworldnews, chainwire) produce unstable and extreme metric values, including perfect precision, which are not statistically reliable and should not be interpreted as evidence of predictive performance.

Overall, these findings indicate that variation in predictive performance is primarily driven by the choice of news source. While no provider achieves strong agreement with actual Bitcoin price movements, some sources consistently exhibit marginally higher predictive signal than others. This suggests that source-level filtering based on historical $\kappa$ may be more effective than indiscriminate aggregation in news-driven forecasting systems.

\subsection{Effect of News Integration on Forecasting Performance}

%
%
%

\begin{table*}
	\centering
	\caption{Forecasting performance of Chronos under three news integration scenarios, with Diebold--Mariano (DM) test statistics and associated $p$-values computed relative to the Baseline (No News). Best metric values are highlighted in bold.}
	\label{tab:news_adjustment_results}
	\renewcommand{\arraystretch}{1.3}
	\small
	\begin{tabular}{lccccccc}
		\toprule
		Scenario
		& MAE & MSE & RMSE
		& DM$_{\text{MSE}}$
		& $p_{\text{MSE}}$
		& DM$_{\text{MAE}}$
		& $p_{\text{MAE}}$ \\
		\midrule
		Baseline (No News)
		& 647.57
		& 969{,}728.46
		& 984.75
		& --- & --- & --- & --- \\
		
		Standard News Integration
		& 645.51
		& 961{,}222.95
		& 980.42
		& $+0.98$ & 0.325
		& $+0.60$ & 0.546 \\
		
		Proposed News Adjustment
		& \textbf{643.96}
		& \textbf{958{,}447.26}
		& \textbf{979.00}
		& $+1.40$ & 0.162
		& $+1.21$ & 0.228 \\
		
		\bottomrule
		\multicolumn{8}{l}{%
			\footnotesize All $p$-values $> 0.05$;
			no statistically significant improvement
			over Baseline detected.}
	\end{tabular}
\end{table*}

In cryptocurrency forecasting research, improvements in standard regression metrics — such as MAE, MSE, and RMSE — are frequently interpreted as evidence that incorporating external signals, including news-derived sentiment, enhances predictive performance.
However, metric improvement alone does not constitute statistically
reliable evidence of genuine forecasting gain. This subsection
examines this concern directly by evaluating whether the news-driven
adjustments proposed produce improvements that are statistically
distinguishable from random variation, using the Diebold--Mariano
test.

The prediction task is based on an hourly Bitcoin closing-price
dataset transformed into supervised learning instances using a
rolling window with step size 1, an input sequence length of 96,
and an 8-step prediction horizon. The evaluation period spans from
\texttt{2024-10-05} to \texttt{2024-12-08}, yielding 1,439 test
samples. Since consecutive instances share seven out of eight target
time steps under the rolling-window structure, forecast errors are
substantially autocorrelated. To account for this dependence, the
DM test is conducted with horizon parameter $h = 8$, consistent
with the forecast horizon and overlap structure of the evaluation.
Table~\ref{tab:news_adjustment_results} compares forecasting
performance under three scenarios:
(i)~\textit{Baseline (No News)}, representing Chronos's original
predictive capability without external news information;
(ii)~\textit{Standard News Integration}, where news-derived signals
are directly incorporated into the forecasting process; and
(iii)~\textit{Proposed News Adjustment}, which applies the refined
news-processing mechanism described in
Section~\ref{subsubsec:news_features}.

At the level of point estimates, both news-enhanced scenarios yield lower forecasting errors than the Baseline across all three regression metrics. The Proposed News Adjustment achieves the lowest errors, with an MAE of 643.96, MSE of 958,447.26, and RMSE of 979.00, corresponding to relative reductions of 0.56\%, 1.17\%, and 0.58\%, respectively, compared to the Baseline. The Standard News Integration also produces slightly lower errors than the Baseline, although the improvements are smaller than those of the proposed approach

However, the DM test results provide a more cautious
interpretation. For the \textit{Proposed News Adjustment}, the
MSE-based DM statistic is $+1.40$ ($p = 0.162$), while the
MAE-based statistic is $+1.21$ ($p = 0.228$). Similarly, the
\textit{Standard News Integration} scenario yields non-significant
results under both loss functions
($\text{DM}_{\text{MSE}} = +0.98$, $p = 0.325$;
$\text{DM}_{\text{MAE}} = +0.60$, $p = 0.546$). Although all DM
statistics are positive — suggesting modest directional improvements
in forecast accuracy relative to the Baseline — none reach
conventional significance thresholds ($p < 0.05$). 

Taken together, these findings reinforce the conclusions of Section~\ref{subsec:quantitative_analysis_experiments}; while news integration produces modest numerical improvements in conventional forecasting metrics, these gains are not statistically robust under rigorous forecast comparison. The results therefore suggest that news-derived features provide only limited incremental predictive value for short-horizon Bitcoin forecasting. More broadly, the findings highlight the importance of statistical validation in financial forecasting research, as reliance on small improvements in aggregate error metrics alone may overstate the practical utility of external information sources.

\section{Conclusion}

This study investigated the predictive utility and limitations of news-derived sentiment in cryptocurrency forecasting using a systematic large language model (LLM)-based framework. Motivated by the growing use of sentiment signals in financial prediction, we examined whether news content provides independent and reliable predictive information beyond historical market dynamics.

We developed a comprehensive experimental framework combining a large-scale cryptocurrency news corpus of 229,172 articles. A temporally constrained subset of this corpus was processed using dual LLM-based sentiment extraction (DeepSeek-R1 and LLaMA 3 8B Instruct), resulting in 134,364 and 132,433 annotated samples respectively. Structured sentiment representations capturing directional impact, temporal relevance, and intensity were then constructed to enable multi-level evaluation covering classification performance, source-level reliability, and downstream forecasting integration.

Empirical results consistently indicate that news-derived sentiment provides limited predictive signal for short-term Bitcoin price direction. Across all tested configurations and prediction horizons, performance remains close to random baseline levels, indicating negligible agreement beyond chance.

A key finding of this study is the substantial heterogeneity in sentiment reliability across news providers. Source identity emerges as the dominant determinant of predictive signal quality, with strong variation observed across providers. In contrast, widely used high-volume aggregators exhibit weak predictive alignment, while certain smaller curated sources show comparatively stronger—but still limited—signal quality. This highlights the importance of source-aware design in news-based financial forecasting systems and challenges the assumption that broader news aggregation improves predictive performance.

Although integrating news signals into the Chronos forecasting model yields modest improvements in traditional error metrics, statistical evaluation using the Diebold--Mariano test indicates that these gains are not statistically significant. This finding underscores the importance of formal predictive accuracy testing, as improvements in aggregate error measures may not reflect genuine forecasting gains.

Overall, the results challenge optimistic assumptions regarding the standalone predictive power of news-derived sentiment in cryptocurrency markets. The study emphasizes the need for rigorous statistical validation, reproducible evaluation frameworks, and source-aware modeling when incorporating textual signals into financial forecasting systems.

Finally, this work provides publicly available benchmark datasets and a reproducible dual-LLM sentiment extraction pipeline, supporting future research on source-aware sentiment modeling, statistically validated forecasting frameworks, and robust evaluation of textual signals in volatile financial markets.

	\section*{CRediT Authorship Contribution Statement}
	\textbf{Author 1:} Conceptualization, Data curation, 
	Methodology, Software, Formal analysis, Investigation, 
	Visualization, Writing -- original draft, 
	Writing -- review and editing.\\
	\textbf{Author 2:} Conceptualization, Methodology, 
	Supervision, Writing -- review and editing.
	
	\section*{Declaration of Competing Interest}
	The authors declare that they have no known competing financial interests or personal relationships that could have appeared to influence the work reported in this paper.
	

	\section*{Data Availability}
	The datasets and code supporting this study are publicly 
	available. The cryptocurrency news corpus spanning 2020--2025 
	is available on the Hugging Face Datasets platform at \cite{coindesk_dataset_2026}. 
	The LLM-derived sentiment annotation dataset is available 
	at \cite{impact_dataset_2026}.
	Implementation code is publicly available on GitHub 
	at \cite{github_code_2026}.

	\section*{Declaration of Generative AI and AI-assisted 
		Technologies in the Writing Process}
	
	During the preparation of this work the authors used 
	ChatGPT (OpenAI) in order to refine language, improve 
	clarity, and polish certain passages of the manuscript. 
	After using this tool, the authors reviewed and edited 
	the content as needed and take full responsibility for 
	the content of the published article.

	\FloatBarrier
	\bibliographystyle{unsrt}
	\bibliography{cas-refs}
	
%
	
	\onecolumn
	\setlength{\extrarowheight}{4pt} 
	\setlength{\LTcapwidth}{\linewidth}
	\small
	\begin{longtable}{
			>{\centering\arraybackslash}m{1.5cm}
			>{\centering\arraybackslash}m{0.75cm}
			>{\centering\arraybackslash}m{1.5cm}
			>{\centering\arraybackslash}m{1.5cm}
			>{\centering\arraybackslash}m{2cm}
			>{\centering\arraybackslash}m{2cm}
			>{\centering\arraybackslash}m{2cm}
			>{\centering\arraybackslash}m{1.9cm}
		}
		\caption{Review of prior studies on cryptocurrency price prediction using sentiment data. SD, PD, TI, and BD denote sentiment data, price data, technical indicators, and blockchain data, respectively.}
		\label{tab:literature-review} \\
		\hline
		
		\text{Reference} &
		\text{Year} &
		\makecell{Input Data\\ Categories} &
		\makecell{Prediction\\ Target} &
		\makecell{Sentiment\\ Data Type} &
		\makecell{Sentiment Data\\ Availability} &
		\makecell{Baseline\\ Evaluation} &
		\makecell{Code\\ Availability}\\
		\hline
		\endfirsthead
		
		\multicolumn{8}{c}{\textbf{Table \thetable{} -- continued from previous page}} \\
		
		\hline
		\text{Reference} &
		\text{Year} &
		\makecell{Input Data\\ Categories} &
		\makecell{Prediction\\ Target} &
		\makecell{Sentiment\\ Data Type} &
		\makecell{Sentiment Data\\ Availability} &
		\makecell{Baseline\\ Evaluation} &
		\makecell{Code\\ Availability}\\
		\hline
		\endhead
		
		\hline \multicolumn{8}{r}{\textbf{Continued on next page}} \\
		\endfoot
		\hline
		\endlastfoot
		
		\hline
		\endlastfoot
		
		\cite{arslan2025bitcoin}
		& 2025
		& SD, PD
		& BTC
		& Twitter data
		& Yes
		& Yes
		& No \\
		\hline
		
		\cite{ben2025forecasting}
		& 2025
		& TI, BD, SD
		& BTC
		& Google Trends
		& No
		& No
		& No \\
		\hline
		
		\cite{tiwari2025swarm}
		& 2025
		& SD, PD
		& BTC
		& Twitter data
		& Yes
		& Yes
		& No \\
		\hline
		
		\cite{rateb2024predicting}
		& 2024
		& SD, PD
		& BTC, ETH, BNB
		& Twitter data, Google Trends
		& Yes
		& No
		& No \\
		\hline
		
		\cite{hossain2024finbert}
		& 2024
		& SD, PD
		& BTC, ETH
		& News articles
		& Yes
		& No
		& Yes \\
		\hline
		
		\cite{patel2024deep}
		& 2024
		& SD, PD
		& BTC
		& Twitter data
		& Yes
		& Yes
		& Yes \\
		\hline
		
		\cite{perera2024cryptocurrency}
		& 2024
		& SD, PD
		& BTC
		& Twitter data
		& Yes
		& No
		& No \\
		\hline
		
		\cite{subramanian2024decision}
		& 2024
		& SD, PD
		& BTC
		& News, Social media
		& No
		& No
		& No \\
		\hline
		
		\cite{rateb2024cryptocurrency}
		& 2024
		& SD, PD
		& BTC, ETH, BNB
		& Twitter data, Google Trends
		& Yes
		& No
		& No \\
		\hline
		
		\cite{khan2024crypto}
		& 2024
		& SD, PD
		& BTC
		& Twitter data
		& Yes
		& No
		& No \\
		\hline
		
		\cite{saleem2024twitter}
		& 2024
		& SD
		& BTC
		& Twitter data
		& No
		& Yes
		& Yes \\
		\hline
		
		\cite{balci2023improving} & 2023 & PD, SD & BTC, ETH, ... & Twitter data & No & Yes & No \\
		\hline
		
		\cite{bhatt2023machine} & 2023 & PD, SD & BTC & Twitter data & No & Yes & No \\
		\hline
		
		\cite{gb2023cryptocurrency} & 2023 & PD, SD & BTC & Twitter data & No & No & No \\
		\hline
		
		\cite{jain2023analyzing} & 2023 & PD, SD & AVAX, XRP, ... & Twitter data & No & Yes & No \\
		\hline
		
		\cite{kochliaridis2023combining} & 2023 & TI, SD & BTC, ETH & Google Trends & Yes & No & Yes \\
		\hline
		
		\cite{mariappan2023forecasting} & 2023 & PD, SD & XMR, LTC, ORY, BTC & Social media & No & No & No \\
		\hline
		
		\cite{singh2023bitcoin} & 2023 & PD, SD & BTC & Twitter data & No & No & No \\
		\hline
		
		\cite{zhou2023multi} & 2023 & PD, SD & BTC, ETH, ... & Google Trends, Twitter data & No & Yes & No \\
		\hline
		
		\cite{ider2204forecasting} & 2022 & SD & BTC, ETH & News articles, Twitter data, Reddit posts & No & No & No \\
		\hline
		\cite{liu2022finrl} & 2022 & PD, SD & Financial market data & News, Social media & Yes & No & Yes \\
		\hline
		\cite{mustafaoglu2022lstm} & 2022 & SD & BTC, ETH, DOGE & Corporate sentiment & No & No & No \\
		\hline
		\cite{sarikaya2022deep} & 2022 & SD & BTC & Twitter data & Yes & No & No \\
		\hline
		\cite{agarwal2021prediction} & 2021 & PD, SD & DOGE & Twitter data & No & Yes & No \\
		\hline
		\cite{jaquart2021short} & 2021 & TI, BD, SD & BTC & Twitter data & No & Yes & No \\
		\hline
		\cite{shahbazi2021improving} & 2021 & PD, BD, SD & LTC, XMR & Google Trends, Twitter data & No & No & No \\
		\hline
		\cite{toriola2021prediction} & 2021 & PD, SD & BTC & Twitter data & Yes & No & No \\
		\hline
		\cite{ibrahim2020price} & 2020 & SD & BTC & Twitter data, News & No & No & No \\
		\hline
		\cite{vanderbilt2020applied} & 2020 & PD, SD & BTC, XRP, LTC & Google Trends & No & Yes & No \\
		\hline
		\cite{nasir2019forecasting} & 2019 & PD, SD & BTC & Google Trends & Yes & Yes & No \\
		\hline
		\cite{valencia2019price} & 2019 & PD, SD & BTC, ETH, ... & Twitter data & Yes & Yes & No \\
		\hline
		\cite{struga2018bitcoin} & 2018 & PD, BD, SD & BTC & Google Trends & No & No & No \\
		\hline
		\cite{lamon2017cryptocurrency} & 2017 & SD, PD & BTC, ETH, LTC & News articles, Twitter data & No & No & No \\
		\hline
	
	\end{longtable}

\onecolumn
\small
\setlength{\tabcolsep}{3pt}
\begin{longtable}{@{}
		p{2.3cm}
		S[table-format=4.0]
		S[table-format=4.0]
		S[table-format=3.2]
		S[table-format=3.2]
		S[table-format=3.2]
		S[table-format=1.4]
		@{}}
	\caption{Comparative evaluation of Bitcoin price prediction performance across different news sources.}
	\label{news_source_evaluation} \\
	\toprule
	{News Source} & {Total Samples} & {Correct Pred.} & {Weighted Precision} & {Weighted Recall} & {Weighted F1-Score} & {Cohen's $\kappa$} \\
	\midrule
	\endfirsthead
	
	\caption[]{Comparative evaluation of Bitcoin price prediction performance across different news sources.} \\
	\toprule
	{News Source} & {Total Samples} & {Correct Pred.} & {Weighted Precision} & {Weighted Recall} & {Weighted F1-Score} & {Cohen's $\kappa$} \\
	\midrule
	\endhead
	
	\midrule
	\multicolumn{7}{r}{Continued on next page} \\
	\midrule
	\endfoot
	
	\bottomrule
	\endlastfoot
	
	krakenblog & 2 & 2 & 100.00 & 100.00 & 100.00 & 0.0000 \\
	financialtimes\_crypto\_ & 34 & 20 & 75.37 & 58.82 & 64.68 & 0.0124 \\
	bitdegree & 194 & 110 & 59.01 & 56.70 & 57.38 & 0.1176 \\
	coinpaprika & 441 & 248 & 65.06 & 56.24 & 58.71 & 0.0912 \\
	cryptoknowmics & 294 & 164 & 62.91 & 55.78 & 57.69 & 0.0956 \\
	bitfinexblog & 76 & 42 & 74.97 & 55.26 & 61.32 & 0.0358 \\
	nft\_news & 689 & 365 & 56.97 & 52.98 & 54.14 & 0.0415 \\
	cryptodaily & 1295 & 684 & 53.22 & 52.82 & 52.94 & 0.0539 \\
	cryptonews & 2188 & 1151 & 55.82 & 52.61 & 53.62 & 0.0282 \\
	cryptopotato & 2019 & 1062 & 55.48 & 52.60 & 53.35 & 0.0474 \\
	coincu & 664 & 349 & 64.26 & 52.56 & 55.86 & 0.0273 \\
	thecryptobasic & 794 & 415 & 59.09 & 52.27 & 54.11 & 0.0341 \\
	coinpedia & 5028 & 2627 & 52.88 & 52.25 & 52.45 & 0.0397 \\
	zycrypto & 753 & 393 & 63.30 & 52.19 & 55.22 & 0.0294 \\
	coinpaper & 263 & 137 & 57.84 & 52.09 & 53.70 & 0.0271 \\
	bloomberg\_crypto\_ & 127 & 66 & 55.44 & 51.97 & 53.20 & -0.0062 \\
	crypto\_news & 1633 & 845 & 53.72 & 51.75 & 52.36 & 0.0211 \\
	dailyhodl & 1856 & 959 & 58.19 & 51.67 & 53.58 & 0.0104 \\
	ambcrypto & 2071 & 1069 & 53.83 & 51.62 & 52.22 & 0.0272 \\
	cryptointelligence & 688 & 355 & 55.84 & 51.60 & 52.90 & 0.0093 \\
	trustnodes & 227 & 117 & 61.20 & 51.54 & 54.87 & -0.0477 \\
	themerkle & 390 & 201 & 53.73 & 51.54 & 51.88 & 0.0414 \\
	thenewscrypto & 1477 & 759 & 53.93 & 51.39 & 52.04 & 0.0261 \\
	thecoinrise & 945 & 485 & 53.28 & 51.32 & 52.00 & 0.0029 \\
	coingape & 3896 & 1999 & 53.05 & 51.31 & 51.86 & 0.0133 \\
	invezz & 820 & 419 & 54.89 & 51.10 & 52.08 & 0.0193 \\
	timestabloid & 1139 & 582 & 52.82 & 51.10 & 51.49 & 0.0240 \\
	cointurken & 5042 & 2569 & 55.94 & 50.95 & 52.39 & 0.0036 \\
	cointelegraph & 2094 & 1066 & 56.10 & 50.91 & 52.44 & -0.0010 \\
	coinquora & 1367 & 694 & 55.79 & 50.77 & 52.13 & 0.0080 \\
	coinotag & 11953 & 6066 & 54.82 & 50.75 & 51.89 & 0.0053 \\
	bitcoinmagazine & 664 & 337 & 80.36 & 50.75 & 59.57 & 0.0034 \\
	forbes & 471 & 239 & 65.92 & 50.74 & 54.92 & 0.0066 \\
	newsbtc & 3004 & 1522 & 52.21 & 50.67 & 51.15 & 0.0034 \\
	bitcoinsistemi & 3444 & 1743 & 52.91 & 50.61 & 51.36 & -0.0060 \\
	decrypt & 1454 & 735 & 54.98 & 50.55 & 51.73 & 0.0064 \\
	bitcoin.com & 2426 & 1225 & 55.65 & 50.49 & 51.94 & -0.0007 \\
	cryptoglobe & 848 & 428 & 59.22 & 50.47 & 53.00 & -0.0105 \\
	cryptonewsz & 985 & 497 & 53.42 & 50.46 & 51.42 & -0.0135 \\
	coindesk & 1861 & 939 & 54.28 & 50.46 & 51.45 & 0.0072 \\
	cryptopolitan & 2741 & 1371 & 53.21 & 50.02 & 50.92 & -0.0070 \\
	ethereumworldnews & 2 & 1 & 100.00 & 50.00 & 66.67 & 0.0000 \\
	livebitcoinnews & 718 & 358 & 49.93 & 49.86 & 49.89 & -0.0039 \\
	finbold & 1029 & 513 & 52.81 & 49.85 & 50.67 & -0.0081 \\
	seekingalpha & 898 & 447 & 56.89 & 49.78 & 51.87 & -0.0236 \\
	btcpulse & 209 & 104 & 53.63 & 49.76 & 50.45 & 0.0125 \\
	utoday & 2621 & 1299 & 56.64 & 49.56 & 51.42 & -0.0095 \\
	theblock & 561 & 278 & 60.01 & 49.55 & 52.50 & -0.0200 \\
	bitcoinist & 1113 & 550 & 53.01 & 49.42 & 50.29 & -0.0081 \\
	cryptobriefing & 757 & 373 & 61.38 & 49.27 & 52.55 & -0.0152 \\
	thedefiant & 469 & 229 & 55.65 & 48.83 & 50.48 & -0.0135 \\
	tipranks & 282 & 137 & 54.38 & 48.58 & 50.18 & -0.0335 \\
	bitcoinworld & 1147 & 547 & 51.89 & 47.69 & 48.82 & -0.0465 \\
	cryptocompare & 17 & 8 & 48.12 & 47.06 & 47.43 & -0.0699 \\
	chainwire & 15 & 7 & 100.00 & 46.67 & 63.64 & 0.0000 \\
	blockworks & 160 & 73 & 64.80 & 45.62 & 51.53 & -0.0961 \\
	coinnounce & 115 & 52 & 54.99 & 45.22 & 48.52 & -0.1383 \\
	cryptocoinnews & 28 & 12 & 57.94 & 42.86 & 44.32 & -0.0182 \\
	huobi & 29 & 10 & 84.16 & 34.48 & 45.95 & -0.0338 \\
	
\end{longtable}
	
\end{document}